%% file: iclr2027_conference.tex
\documentclass{article} 
\usepackage{iclr2027_conference,times}

\input{math_commands.tex}

\usepackage[utf8]{inputenc} 
\usepackage[T1]{fontenc}    
\usepackage{hyperref}       
\usepackage{url}            
\usepackage{booktabs}       
\usepackage{amsfonts}       
\usepackage{nicefrac}       
\usepackage{microtype}      
\usepackage{xcolor}         
\usepackage{graphicx}
\usepackage{subcaption} 
\usepackage{makecell}
\usepackage{amsmath}
\usepackage{xspace} 
\usepackage{caption}
\usepackage{tablefootnote}
\usepackage{wrapfig}
\usepackage{multirow}
\usepackage{float}
\usepackage{fvextra}

\newcommand{\zmh}[1]{#1}

\title{Zero- and Multi-Event Temporal Grounding with Multimodal Large Language Model}

\author{Minghang Zheng$^1$, Jingli Wei$^1$, Hong-Yi Yang$^1$, Hong Gao$^2$, Yutong Xu$^2$, Yuxin Peng$^1$, Yang Liu$^{1}$~\thanks{Corresponding author} \\
$^1$Wangxuan Institute of Computer Technology, Peking University \qquad
$^2$ZTE Corporation\\
\texttt{\{minghang,pengyuxin,yangliu\}@pku.edu.cn } \\ 
\texttt{\{jingliwei,hyyang25\}@stu.pku.edu.cn} \\ 
\texttt{\{gao.hong,xu.yukon\}@zte.com.cn }
}

\iclrfinalcopy 
\begin{document}

\maketitle

\input{sections/0_abstract}
\input{sections/1_introduction}
\input{sections/2_related_work}
\input{sections/3_dataset}
\input{sections/4_method}
\input{sections/5_experiments}
\input{sections/6_conclusion}

\subsection*{AI use statement}

In this work, we used generative AI tools for [assist with translation, generate synthetic data sets, clean and reformat dataset, and implement methods].
We have not used generative AI tools for [propose or refine hypotheses, design or provide feedback on research methodology or experiments, support qualitative and thematic data analysis, and interpret results],
and [help develop theoretical models or conceptual frameworks, formulate mathematical claims, provide critical ingredients for proving mathematical claims, and assist in the writing of proofs] are not applicable to this work.
Additionally, we used generative AI tools for [summarize or analyse existing literature]. We have reviewed all AI-assisted work. [LLM-helped translations have been checked by authors]. We take responsibility for the final content of this work,
including text, claims or artifacts produced with the aid of generative AI.

\subsection*{Ethics statement}
Our work uses publicly available video datasets and does not involve direct interaction with human subjects or the collection of new personally identifiable information. As with large-scale web video datasets and MLLM-assisted annotation, the resulting data and models may inherit biases from their source data or annotation models. We therefore encourage responsible use of the dataset and models for research purposes and caution against deployment in high-stakes applications without additional validation for privacy, fairness, and reliability.

\subsection*{Reproducibility statement}

We provide detailed information to facilitate reproducibility of our work. Section~\ref{sec:dataset_chap} describes the construction of the AnyMoment dataset, and Section~\ref{sec:method} presents the formulation and implementation of EGO. Further details are provided in the appendix: Appendix~\ref{app:data} reports dataset and annotation statistics and quality analysis; Appendix~\ref{app:method_details} provides implementation details for data partitioning, video input, SFT, RL training, difficulty modeling, and reward design; Appendix~\ref{app:evaluation_metrics} specifies the evaluation metrics and diagnostic experiments; and Appendix~\ref{app:prompts} lists the prompts used for data construction, training, evaluation, and baseline reproduction. Our AnyMoment dataset, EGO model, and code will be open-sourced after the paper is accepted.

\subsubsection*{Acknowledgments}
This work was supported by the grants from the National
Natural Science Foundation of China (62372014, 62525201, 62432001), Beijing Nova Program and Beijing
Natural Science Foundation (4252040, L247006), ZTE Industry-University-Institute Cooperation Funds under Grant No. IA20240723020-PO0015.

\bibliography{iclr2027_conference}
\bibliographystyle{iclr2027_conference}

\newpage
\appendix
\input{sections/X_appendix.tex}

\end{document}

%% file: math_commands.tex
\usepackage{amsmath,amsfonts,bm}

\def\eqref#1{equation~\ref{#1}}

\def\1{\bm{1}}

\DeclareMathAlphabet{\mathsfit}{\encodingdefault}{\sfdefault}{m}{sl}
\SetMathAlphabet{\mathsfit}{bold}{\encodingdefault}{\sfdefault}{bx}{n}



%% file: sections/0_abstract.tex
\begin{abstract}
Video Temporal Grounding (VTG) aims to localize video segments matching a text query. Conventional VTG methods assume that each query corresponds to exactly one segment, an assumption violated in real-world scenarios where events may occur zero, once, or multiple times. We address this gap by formalizing Any-Moment Temporal Grounding (AMTG), which requires models to predict an arbitrary number of temporal segments, including none. To facilitate research on AMTG, we construct AnyMoment dataset, which includes queries with zero, single, and multiple ground-truth segments. Recently, reinforcement learning (RL) has emerged as an effective paradigm for optimizing multimodal large language models (MLLMs) for VTG. However, AMTG poses two additional challenges: recognizing distinct occurrences of the queried event from complex video content, and providing fine-grained learning signals for individual event predictions, as conventional sequence-level RL objectives assign a single advantage to the entire response and may therefore penalize correct predictions together with incorrect ones. To address these challenges, we propose Event-wise Grounding Optimization (EGO), an RL-based framework for AMTG. First, EGO employs a bivariate difficulty-aware sampling strategy that jointly characterizes the difficulty of recognizing event occurrences and locating their temporal extents, enabling RL to focus on samples that are challenging yet learnable. Second, we propose an occurrence-aware chain-of-thought reasoning strategy that identifies fine-grained descriptions of individual event occurrences and transforms them into discriminative subqueries, facilitating the localization of multiple similar or closely related events. Third, we introduce fine-grained event-level credit assignment, which computes event-specific advantages within each rollout group and assigns them to the corresponding output tokens, explicitly reinforcing correct event predictions while penalizing erroneous ones. Experiments show that EGO achieves state-of-the-art performance on AnyMoment and public multi-segment VTG benchmarks, demonstrating its effectiveness across diverse temporal grounding scenarios. Code is available at \url{https://github.com/oceanflowlab/AMTG}.
\end{abstract}

%% file: sections/1_introduction.tex
\section{Introduction}

\begin{figure}[t]
\centering
\includegraphics[width=\textwidth]{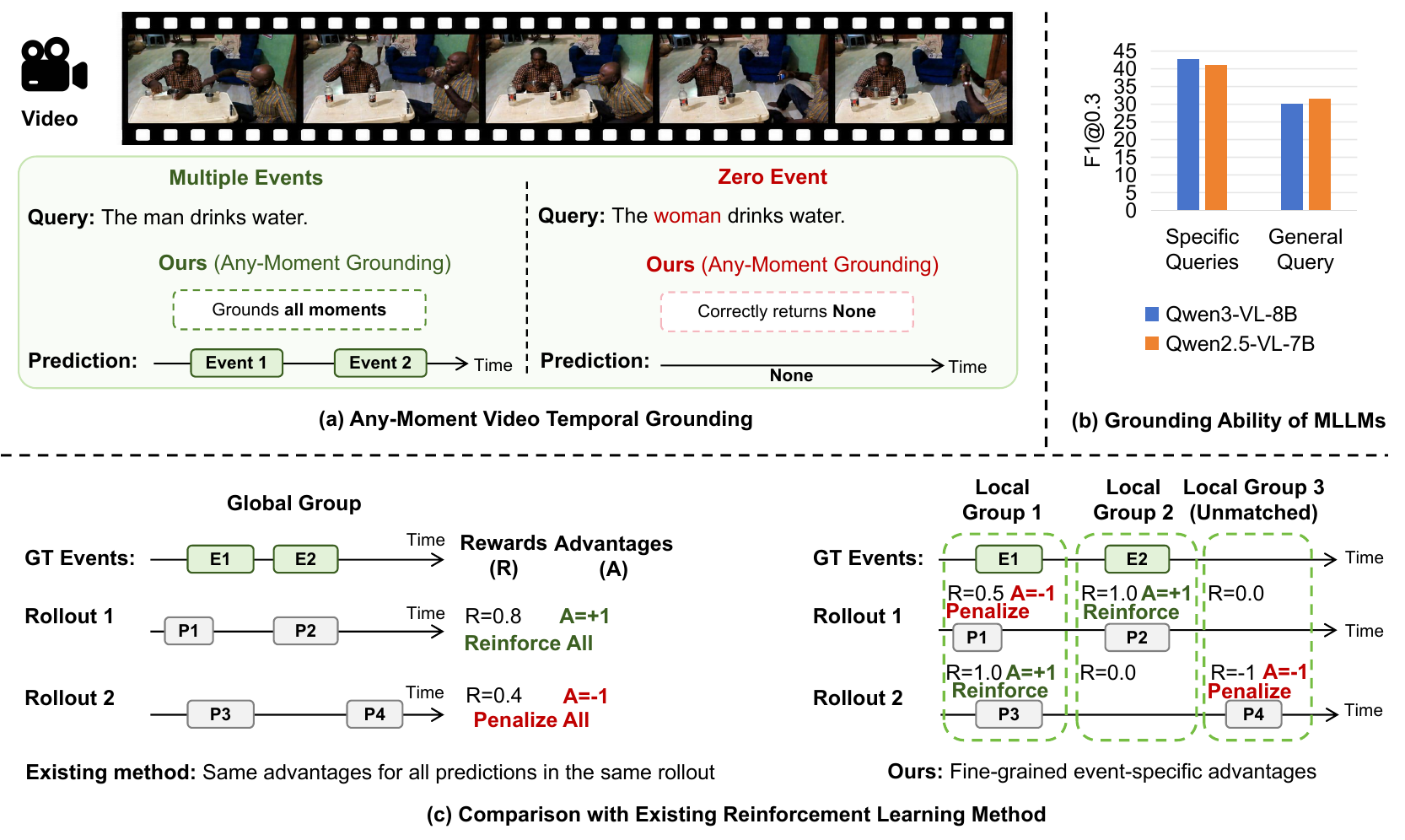}
\caption{\textbf{(a)} Any-Moment Temporal Grounding supports an arbitrary number of output events, including zero.
\textbf{(b)} MLLMs achieve higher grounding performance (F1@0.3) with occurrence-specific queries than with a general query covering multiple occurrences. \textbf{(c)} 
Existing reinforcement learning methods apply the same advantage to all predictions within a rollout, potentially reinforcing erroneous predictions (P1) or penalizing correct ones (P3). Our event-level credit assignment compares predictions within local groups associated with individual ground-truth events, with a separate group for unmatched predictions, providing event-specific learning signals.
}
\label{fig:teaser}
\end{figure}

Video Temporal Grounding (VTG) aims to localize video segments corresponding to a natural language query. Conventional VTG benchmarks and methods~\citep{gao2017tall,krishna2017dense,unitime2025,wang2025timer1} typically assume that each query corresponds to \textit{exactly one} target event. In real-world applications, however, a queried event may be absent or recur at different points in a video. As illustrated in Fig.~\ref{fig:teaser}(a), ``The man drinks water'' matches multiple distinct moments, whereas ``The woman drinks water'' has no matching moment. A model operating under the single-event assumption may miss valid occurrences or predict a segment for an absent event. In this work, we generalize VTG to support an arbitrary number of output events, including zero. We term this task \textbf{Any-Moment Temporal Grounding (AMTG)}.

A few recent efforts have extended VTG beyond single-event retrieval. QV-M2~\citep{cao2025qv-m2} adds multi-event queries to QVHighlights~\citep{mdetr}, while MUSEG~\citep{luo2025museg}, OMTG~\citep{xu2026omtg} and TimeLens2~\citep{zhu2026timelens2} develop datasets and reinforcement learning (RL) methods for grounding multiple occurrences. 
However, \textbf{these datasets do not jointly support queries with zero, single, or multiple matching events.}
They lack queries with zero matching events, which leaves models without the ability to reject non-matching results.
Beyond data coverage, \textbf{existing RL objectives typically assign a shared advantage to all event predictions within a response, rather than providing fine-grained learning signals for individual event predictions.}
Specifically, MUSEG, OMTG, and TimeLens2~\citep{luo2025museg,xu2026omtg,zhu2026timelens2} optimize multi-event grounding by aggregating prediction quality into a response-level reward, from which a shared advantage is assigned to the generated sequence. A single response, however, can contain both accurate and erroneous event predictions. This shared advantage cannot distinguish which individual predictions should be reinforced or penalized. The left side of Fig.~\ref{fig:teaser}(c) shows the consequence: P1 receives positive feedback despite inaccurate localization because its rollout scores well overall, while the accurate P3 is penalized because its rollout receives a lower reward.

To address zero-event grounding, \textbf{we construct the AnyMoment dataset, covering zero, single, and multiple event occurrences, and introduce a rejection reward that explicitly encourages the model to reject a query when its target event is absent.} AnyMoment is built with an automated caption-centric annotation pipeline for multi-event samples, while challenging zero-event queries are constructed by minimally modifying valid descriptions so that they remain semantically similar but no longer match the video. To further optimize multi-event grounding, we propose \textbf{Event-wise Grounding Optimization (EGO), an RL-based framework for AMTG that makes individual event occurrences explicit in both the reasoning process and the optimization signal.}
First, AMTG requires the number of predicted events to be correct, and the time boundaries of each event to be precise. For some samples, it is difficult to identify all occurrences, while for others, it is difficult to determine their time boundaries accurately. Therefore, we propose \textit{bivariate difficulty-aware sampling} to jointly characterize the difficulty of recognizing event occurrences and locating their temporal boundaries, selecting challenging yet learnable samples for RL. Secondly, we find that MLLMs~\citep{yang2025qwen3,yang2025vqals,E250336} achieve better localization with specific queries describing individual occurrences than with a general query covering them all, as shown in Fig.~\ref{fig:teaser}(b). Therefore, we propose \textit{occurrence-aware chain-of-thought (CoT) reasoning} to identify the distinctive details of each matching occurrence and express them as a discriminative subquery before predicting its temporal boundaries. Details such as participant attributes, surrounding actions, and scene context help distinguish otherwise similar occurrences. When no occurrence matches, the model explains the mismatch and returns an empty prediction. Finally, to distinguish the contributions of individual event predictions, we further introduce \textit{event-level credit assignment} that compares predictions across rollouts within local groups associated with individual ground-truth events and treats unmatched predictions separately. It computes event-specific advantages and assigns them to the corresponding output tokens. As shown on the right of Fig.~\ref{fig:teaser}(c), this allows accurate and erroneous predictions within the same response to receive different learning signals, directly addressing the credit assignment problem of a shared sequence-level advantage. For a missed occurrence, its learning signal is instead assigned to the response-ending tokens, so stopping before all matching moments are reported can be penalized. 

Our contributions are: (1) We formalize AMTG and construct the AnyMoment dataset encompassing queries with zero, single, and multiple ground-truth events, together with a rejection reward for learning to handle absent events. (2) We propose EGO, an RL-based framework combining bivariate difficulty-aware sampling, occurrence-aware CoT that generates discriminative subqueries for localization, and event-level credit assignment that provides fine-grained learning signals for individual predictions. (3) Extensive experiments demonstrate state-of-the-art performance on AnyMoment test set and public multi-event VTG benchmarks.

%% file: sections/2_related_work.tex
\section{Related Work}

\paragraph{Video Temporal Grounding Datasets}
Conventional benchmarks~\citep{oncescu2021querydvideodatasethighquality,du2025dataset}, including ActivityNet Captions~\citep{krishna2017dense}, Charades-STA~\citep{gao2017tall}, TACoS~\citep{regneri2013tacos}, and DiDeMo~\citep{didemo}, primarily evaluate single-moment retrieval. QVHighlights~\citep{mdetr} and QV-M2~\citep{cao2025qv-m2} support multiple relevant moments but remain focused on Vlog and News videos. More recent efforts expand multi-segment supervision through action localization annotations in MUSEG~\citep{luo2025museg} and automated video annotation in OMTG~\citep{xu2026omtg} and TimeLens2-93K~\citep{zhu2026timelens2}. Despite this progress, they still focus on queries with at least one matching segment. These datasets therefore provide limited support for learning when to reject a query. NExT-VMR~\citep{qin2025gvmr} includes both multi-event and zero-event queries. However, its data is not publicly accessible, limiting reproducibility and community reuse; its reliance on manually annotated relation tuples also makes expansion to new videos labor-intensive. To bridge this gap, we introduce the AnyMoment dataset encompassing queries with zero, single, and multiple ground-truth events, together with a rejection reward for learning to handle absent events.

\paragraph{Single-Segment Video Temporal Grounding}
Traditional VTG methods localize a target moment through proposal-based matching~\citep{gao2017tall,xiao2021boundary,liu2021adaptive,bhowmik2023revisiting} or direct boundary prediction~\citep{yuan2019find,mun2020local,zhang2020learning,pan2023scanning,mu2024snag}. MLLM-based approaches~\citep{zheng2026omnivtg,unitime2025,Zheng_2026_ICML,zeng2025distime} such as VTimeLLM~\citep{huang2024vtimellm} and TimeChat~\citep{ren2024timechat} formulate grounding as timestamp generation, while Time-R1~\citep{wang2025timer1}, VideoTG-R1~\citep{videotgr1}, and VideoChat-R1.5~\citep{yan2025videochat} improve localization through reinforcement learning with verifiable rewards. These approaches primarily operate under a single-event formulation, which does not account for rejecting absent events or retrieving all matching occurrences. We address these requirements through AMTG, allowing zero, single, or multiple output segments, and develop EGO to train MLLMs for this setting.

\paragraph{Multi-Segment Video Temporal Grounding}
Recent works~\citep{zhu2026timelens2,Zheng_2026_MM,xu2026omtg} have moved to multi-segment video temporal grounding. FlashMMR~\citep{cao2025qv-m2} refines and verifies multiple candidate moments, while GVMR's BCANet~\citep{qin2025gvmr} uses boundary-aware cross-attention and evidence scores to support multi-event retrieval. More recent MLLM-based~\citep{gao2026sarl,gao2025omniground} methods optimize multi-segment grounding through RL. MUSEG~\citep{luo2025museg} scores predictions through temporal segment matching; OMTG~\citep{xu2026omtg} combines temporal and cardinality rewards with caption-based reasoning rewards; and TimeLens2~\citep{zhu2026timelens2} complements set-level temporal IoU with a Wasserstein reward. Despite their different reward designs, these RL methods aggregate prediction quality at the response level and assign a shared advantage to the generated sequence. Such supervision cannot distinguish the contributions of accurate and erroneous event predictions within the same response. Our EGO addresses this limitation by assigning event-specific advantages to individual predictions, enabling fine-grained credit assignment within each response.

\paragraph{Fine-Grained Credit Assignment}
Fine-grained credit assignment has been studied for multimodal reasoning and multi-turn agents~\citep{wei2025poison,shen2025stegoagent,lei2026eva,lyu2025multi}. Zoom-Zero~\citep{shen2025zoomzero} separates grounding and answering advantages for a single target interval. TimeThink~\citep{li2026timethink} normalizes temporal-clue rewards across events and rollouts, while Credit the Right Box~\citep{han2026creditrightbox} normalizes GT-matched objects' marginal contributions within each response. However, multi-event grounding involves variable numbers and positions of predictions, missed events, and redundant predictions. These methods do not address these challenges, and comparing different predictions across events can favor easy occurrences over improved hard ones. EGO instead groups predictions of the same GT event across rollouts and explicitly handles missed and unmatched predictions, providing comparable local advantages despite inconsistent prediction sets.

%% file: sections/3_dataset.tex
\section{The AnyMoment Dataset}
\label{sec:dataset_chap}

\begin{wraptable}{r}{0.49\textwidth}
\vspace{-0.8em}
\centering
\caption{Target-count composition of temporal grounding datasets.}
\label{tab:dataset_comparison}
\setlength{\tabcolsep}{3.2pt}
\resizebox{\linewidth}{!}{%
\begin{tabular}{llrrr}
\toprule
Dataset & Domain & Zero & Single & Multi \\
\midrule
Anet-Captions~\citep{krishna2017dense} & Activity & 0 & 72.0K & 0 \\
Charades-STA~\citep{gao2017tall} & Activity & 0 & 16.1K & 0 \\
TACoS~\citep{regneri2013tacos} & Cooking & 0 & 18.2K & 0 \\
DiDeMo~\citep{didemo} & Open & 0 & 41.2K & 0 \\
QVHighlights~\citep{mdetr} & Vlog/News & 0 & 5.8K & 2.9K \\
QV-M2~\citep{cao2025qv-m2} & Vlog/News & 0 & 0.74K & 1.47K \\
OMTG~\citep{xu2026omtg} & Open & 0 & 1.37K & 54.82K \\
\midrule
\textbf{AnyMoment-HACS (ours)} & \textbf{Action} & \textbf{13.7K} & \textbf{0.3K} & \textbf{17.3K} \\
\textbf{AnyMoment-InternVid (ours)} & \textbf{Open} & \textbf{12.3K} & \textbf{7.3K} & \textbf{7.3K} \\
\textbf{AnyMoment-Total (ours)} & \textbf{Open} & \textbf{26.0K} & \textbf{7.5K} & \textbf{24.6K} \\
\bottomrule
\end{tabular}%
}
\end{wraptable}

We introduce \textbf{AnyMoment}, a benchmark for Any-Moment Temporal Grounding (AMTG), with explicit support for zero, single, and multiple matching moments.

\textbf{Data Annotation.} The videos of AnyMoment are sourced from two sources: the human-verified action detection dataset HACS~\citep{zhao2019hacs}, and the open-domain dataset InternVid~\citep{wang2023internvid}. HACS~\citep{zhao2019hacs} provides precise temporal action annotations but only closed-set labels. \textbf{For multi-event data}, we prompt an MLLM~\citep{comanici2025gemini25pushingfrontier} to rewrite each action label into a free-form query that semantically summarizes the action and is required to cover all its occurrences in the video. 
We further sample videos from InternVid~\citep{wang2023internvid} to broaden visual coverage. We prompt the MLLM to produce a single query that summarizes the recurring events and returns all timestamps where the event occurs. \textbf{For zero-event data}, we apply a minimal-edit strategy: for each valid query, an MLLM makes the smallest semantic change needed to produce a query that no longer matches the video. This yields rejection samples that are semantically close to positives and therefore require fine-grained visual discrimination.
\textbf{For quality control}, we crop each annotated segment and use an MLLM to verify its semantic consistency with the query, while also checking the unannotated portions for missed occurrences; samples that fail either check are removed. \textbf{For the test set}, we manually annotate a test set across zero-, single-, and multi-events categories, sampling from our data sources with full manual inspection.

\textbf{Data Statistics and Analysis.} As shown in Table~\ref{tab:dataset_comparison}, our AnyMoment contains 58.1K queries, including 26.0K zero-, 7.5K single-, and 24.6K multi-segment queries. AnyMoment therefore supports rejection, conventional single-event grounding, and multi-event grounding within one benchmark. The two subsets remain complementary: AnyMoment-HACS emphasizes repeated human actions, whereas AnyMoment-InternVid contributes broader open-domain coverage. More details and statistics are reported in Appendix~\ref{app:data}.

%% file: sections/4_method.tex
\section{Method}
\label{sec:method}
\begin{figure}[t]
    \centering
    \includegraphics[width=0.9\linewidth]{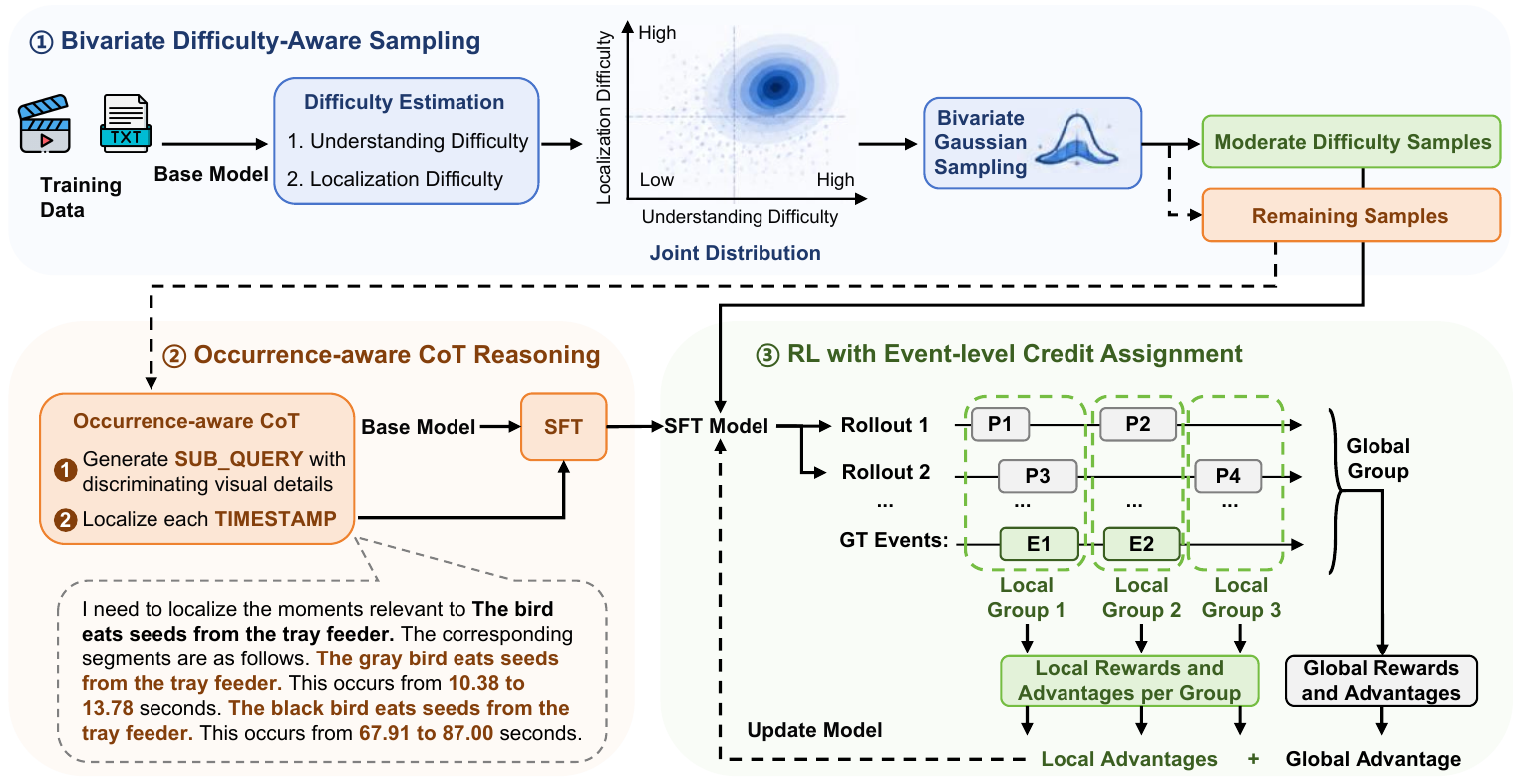}
    \caption{\textbf{Overview of Event-wise Grounding Optimization (EGO).} (1) Bivariate difficulty-aware sampling selects moderately challenging samples for RL and uses the remaining examples for SFT. (2) Occurrence-aware CoT reasoning generates discriminative subqueries and localizes each described occurrence. (3) RL with event-level credit assignment combines local event-specific advantages with a global response-level advantage to update the policy.}
    \label{fig:method}
\end{figure}

\subsection{Overview and Task Formulation}

\textbf{Task Definition.} Given an untrimmed video $V$ and a natural language query $Q$, Any-Moment Temporal Grounding (AMTG) requires the model to output a set of temporal segments $\mathcal{S}=\{S_i=(s_i,e_i)\}_{i=1}^{K}$, where $s_i$ and $e_i$ denote the start and end timestamps of a matching occurrence. Unlike conventional VTG, which assumes $K=1$, AMTG allows zero, one, or multiple segments. We denote the ground-truth set by $\mathcal{S}^{*}=\{S_k^{*}\}_{k=1}^{K^{*}}$ and the predicted set by $\hat{\mathcal{S}}$.

\textbf{Overview.} Successfully solving AMTG requires both recognizing distinct occurrences of the queried event and accurately locating their temporal boundaries. We propose EGO to connect these capabilities through occurrence-aware reasoning and targeted optimization. As illustrated in Fig.~\ref{fig:method}, EGO comprises three components. First, \textit{bivariate difficulty-aware sampling} (Sec.~\ref{sec:sample}) estimates understanding difficulty from whether the grounding outputs contain the correct number of intervals, and localization difficulty from how well those intervals align with ground truth. It selects moderately challenging examples for RL and uses the remaining data for a supervised fine-tuning (SFT) cold start. Next, \textit{occurrence-aware CoT reasoning} (Sec.~\ref{sec:cot}) uses this SFT phase to teach the model to generate specificity-enriched subqueries and localize the described occurrences. Finally, \textit{RL with event-level credit assignment} (Sec.~\ref{sec:rl}) combines event-specific advantages with global response-level feedback, allowing individual predictions within one response to receive distinct learning signals.

\subsection{Bivariate Difficulty-Aware Data Sampling}
\label{sec:sample}

Following recent RL-based VTG methods~\citep{wang2025timer1}, our training pipeline consists of a CoT SFT cold start followed by RL post-training. 
AMTG requires the number of predicted events to be correct, and the time boundaries of each event to be precise. For some samples, it is difficult to identify all occurrences, while for others, it is difficult to determine their time boundaries accurately. 
To select examples for RL, existing approaches~\citep{wang2025timer1,zhang2025timelens,videotgr1} estimate difficulty using a single scalar, such as zero-shot temporal IoU. Such a measure does not distinguish between the two challenges. We therefore estimate them separately and jointly model them to select informative RL examples.

\textbf{Difficulty Estimation.} For each training pair $(V,Q)$ with non-empty ground-truth set $\mathcal{S}^{*}$, we sample $N$ responses from the zero-shot prompt asking the base model to return all matching intervals. Response $n$ yields an interval set $\hat{\mathcal{S}}_n$, and its size $\hat K_n=|\hat{\mathcal{S}}_n|$ is the predicted number of occurrences. Understanding difficulty $d_u$ is the fraction of responses for which $\hat K_n$ differs from $K^{*}$. Localization difficulty $d_l$ measures how poorly those same interval sets align with $\mathcal{S}^{*}$. Formally,
\begin{equation}
 d_u=1-\frac{1}{N}\sum_{n=1}^{N}\mathbb{I}[\hat{K}_n=K^{*}],
 \qquad
 d_l=1-\frac{1}{N}\sum_{n=1}^{N}\mathcal{I}(\hat{\mathcal{S}}_n,\mathcal{S}^{*}).
\end{equation}
Here $\mathcal{I}(\hat{\mathcal{S}}_n,\mathcal{S}^{*})$ is the mean temporal intersection over union (IoU) of one-to-one matched predicted and ground-truth intervals. To calculate $\mathcal{I}$ for a predicted set $\hat{\mathcal{S}}=\{\hat{S}_j\}$, we use the Hungarian algorithm to find the one-to-one assignment $\sigma^{*}$ that maximizes total temporal IoU with $\mathcal{S}^{*}=\{S_k^{*}\}$. We then average the IoUs of the assigned interval pairs:
\begin{equation}
 \sigma^{*}=\arg\max_{\sigma}\sum_{(j,k)\in\sigma}\operatorname{IoU}(\hat{S}_j,S_k^{*}),
 \qquad
 \mathcal{I}(\hat{\mathcal{S}},\mathcal{S}^{*})=
 \begin{cases}
 \displaystyle\frac{1}{|\sigma^{*}|}\sum_{(j,k)\in\sigma^{*}}\operatorname{IoU}(\hat{S}_j,S_k^{*}), & |\sigma^{*}|>0,\\
 0, & |\sigma^{*}|=0.
 \end{cases}
\end{equation}

We provide the data difficulty distributions in the Appendix~\ref{app:difficulty_distribution}.

\textbf{Difficulty-Based Sampling.} Examples that are already easy for the base model offer limited scope for improvement, whereas consistently unsuccessful examples may provide little reward variation for relative policy optimization. We exclude examples with $d_u=d_l=1$ from the RL candidate pool and sample the remaining examples in proportion to a bivariate Gaussian density $\mathcal{N}(\mu,\Sigma)$ over $(d_u,d_l)$. Its center lies in the intermediate-to-high difficulty region, prioritizing examples that are challenging yet learnable across both dimensions. Selected examples form the RL subset, while the remaining training examples provide the CoT SFT cold start shown in Fig.~\ref{fig:method}.

\subsection{Occurrence-Aware Chain-of-Thought Reasoning}
\label{sec:cot}

Our diagnostic study in Fig.~\ref{fig:teaser}(b) shows that decomposing a general multi-event query into specificity-enriched single-event queries improves localization. This motivates a CoT schema that uses the model's semantic understanding to formulate more precise localization targets. Rather than grounding all similar occurrences directly from one general query, the model describes the distinctive visual context of each occurrence and then localizes that description.

\textbf{CoT Format.} For positive queries, the reasoning consists of successive subquery--timestamp pairs, followed by a final answer collecting the predicted intervals. Each subquery preserves the original event semantics while adding discriminative details. The response follows the structure
\begin{quote}\small\ttfamily\raggedright
<think> I need to localize the moments relevant to \{QUERY\}. The corresponding segments are as follows. \{SUB\_QUERY\_1\} This occurs from \{START\_1\} to \{END\_1\} seconds. \ldots\ </think>\\
<answer>[[\{START\_1\}s, \{END\_1\}s], \ldots]</answer>
\end{quote}
An example is shown in Fig.~\ref{fig:method}. For zero-segment queries, the model explains the visual--textual mismatch and returns \texttt{<answer>[]</answer>}, grounding rejection in the observed content.

\textbf{CoT Data and Fine-Tuning.} We construct reasoning annotations using an MLLM~\citep{comanici2025gemini25pushingfrontier}. For positive samples, it receives the video, original query, and ground-truth intervals, and generates a discriminative description for each interval using details such as participant attributes, background context, and surrounding actions. These descriptions are paired with the annotated timestamps. For negative samples, the annotator explains why the minimally edited query does not match the video. We fine-tune the base model on these responses using the training examples not selected for RL. This establishes a prior for occurrence-specific description, temporal localization, and evidence-based rejection.

\subsection{RL with Event-Level Credit Assignment}
\label{sec:rl}

After SFT, we optimize the policy using Group Relative Policy Optimization (GRPO)~\citep{shao2024deepseekmath}. Conventional GRPO assigns a shared advantage to an entire response. As illustrated in Fig.~\ref{fig:teaser}(c), this can penalize accurate predictions along with errors or reinforce erroneous predictions in an otherwise successful response. We address this mismatch by forming local comparison groups for individual events across rollouts and combining their advantages with global response-level feedback, as shown in Fig.~\ref{fig:method}.

\textbf{Local Group Construction.} For each video--query pair, we sample $M$ rollouts. We use $n\in\{1,\ldots,M\}$ to index a rollout and $g\in\mathcal{G}=\{1,\ldots,K^{*},\emptyset\}$ to index a local group. Each ground-truth event $g\leq K^{*}$ defines one group; $g=\emptyset$ is a separate group for predictions that match no ground-truth event. Within each rollout, we assign predicted intervals to ground-truth intervals one-to-one using the Hungarian algorithm with temporal IoU as the matching similarity. Let $\hat{S}_{n,j}$ be prediction $j$ in rollout $n$, and let $U_n$ be its unmatched predictions. Each group receives one score from each rollout:
\begin{equation}
\begin{aligned}
r_{g,n}&=\begin{cases}
\operatorname{IoU}(S_g^{*},\hat{S}_{n,j}), & \text{if prediction }j\text{ matches event }g,\\
0, & \text{if event }g\text{ is missed},
\end{cases} &&g\in\{1,\ldots,K^{*}\},\\[3pt]
r_{\emptyset,n}&=\begin{cases}
-1, & \text{if }U_n\neq\emptyset,\\
0, & \text{if }U_n=\emptyset.
\end{cases}
\end{aligned}
\label{eq:event_score}
\end{equation}
Thus, a matched event is scored by its temporal IoU, a missed event contributes zero, and the unmatched group penalizes a rollout with any extra predictions.

\textbf{Local Advantages and Token Assignment.} For each group $g$, we compare its $M$ scores across rollouts and compute a group-relative advantage:
\begin{equation}
a_{g,n}=\frac{r_{g,n}-\bar r_g}{s_g+\epsilon},\qquad
\bar r_g=\frac{1}{M}\sum_{n=1}^{M}r_{g,n},\qquad
s_g^2=\frac{1}{M-1}\sum_{n=1}^{M}(r_{g,n}-\bar r_g)^2.
\label{eq:local_advantage}
\end{equation}
This comparison gives each event its own learning signal instead of letting the quality of other predictions determine its advantage. For a matched prediction, we assign $a_{g,n}$ to its subquery and timestamp in \texttt{<think>} and the corresponding interval in \texttt{<answer>}; an unmatched prediction receives the advantage of the $\emptyset$ group. If event $g$ is missed, its advantage is assigned to the termination tokens \texttt{</think>} and \texttt{</answer>}: the model ended its response while that event was still unpredicted.

\textbf{Global Rewards and Advantage Fusion.} 
In addition to local event scores, we evaluate each rollout with a response-level global reward:
\begin{equation}
\mathcal{R}^{\mathrm{global}}=\mathcal{R}_{\mathrm{format}}+\mathcal{R}_{\mathrm{match}}+\mathcal{R}_{\mathrm{count}}+\mathcal{R}_{\mathrm{cons}}+\mathcal{R}_{\mathrm{rej}}.
\label{eq:global_reward}
\end{equation}
The format term $\mathcal{R}_{\mathrm{format}}$ enforces the required \texttt{<think>} and \texttt{<answer>} structure. Following MUSEG~\citep{luo2025museg}, $\mathcal{R}_{match}$ provide temporal-alignment feedback using one-to-one segment matching. The count term $\mathcal{R}_{\mathrm{count}}$ checks the number of intervals in the final answer. $\mathcal{R}_{\mathrm{cons}}$ checks whether reasoning-stage timestamps agree with that answer. 
To explicitly guide the model to learn the zero-event decision in the global reward, we also propose a rejection reward $\mathcal{R}_{\mathrm{rej}}$ that encourages the model to accurately reflect the emptiness status of the ground truth, rejecting when it should, and predicting segments when it should not.  Let $K^{*}$ and $\hat K_n$ denote the numbers of ground-truth and predicted segments for rollout $n$. The rejection reward is
$$\mathcal{R}_{rej}=\mathbb{I}(K^* = 0 \text{ and } \hat{K} = 0) \text{ or } (K^* > 0 \text{ and } \hat{K} > 0)$$

The details of the global rewards are provided in the Appendix~\ref{app:global_rewards}. Finally, we normalize $\mathcal{R}^{\mathrm{global}}$ across the $M$ rollouts to obtain the advantages $A_n^{\mathrm{global}}$, which we average with the local advantage for group $g$:
\begin{equation}
A_{g,n}=\frac{A^{\mathrm{global}}_n+a_{g,n}}{2}.
\label{eq:blended_advantage}
\end{equation}
We apply $A_{g,n}$ to the tokens associated with group $g$ in the policy update. Event-level feedback thus distinguishes predictions within one response, while global feedback preserves overall response quality.

%% file: sections/5_experiments.tex
\section{Experiments}
\label{sec:experiments}

\subsection{Datasets and Evaluation}
\label{sec:datasets}

\noindent\textbf{Evaluation Benchmarks.}
We evaluate EGO on the \textit{AnyMoment-HACS} and \textit{AnyMoment-InternVid} test subsets, which assess grounding when the queried event may have zero, one, or multiple occurrences. To assess transfer beyond our benchmark, we also test zero-shot performance on the multi-event \textit{QV-M2} test set~\citep{cao2025qv-m2}. To separately verify the effectiveness of our method, we further train our model on the OMTG~\citep{xu2026omtg} dataset and evaluate on the multi-event \textit{OMTG Bench}. We also evaluate the zero-shot performance on the single-event \textit{Charades-TimeLens}~\citep{zhang2025timelens} benchmark.

\noindent\textbf{Evaluation Metrics.}
For the zero- and multi-event grounding, we report mean temporal IoU (mIoU), temporal F1 (F1@0.5/0.7), and rejection F1 (RejF1). On OMTG Bench, we follow its official metrics~\citep{xu2026omtg}: count accuracy (C-Acc), F1@0.3/0.5/0.7, and mIoU. On Charades-TimeLens, we report tIoU and R1@0.5/0.7. More details are in the Appendix~\ref{app:evaluation_metrics}.

\noindent\textbf{Implementation Details.} We train EGO on AnyMoment using Qwen2.5-VL-7B-Instruct~\citep{bai2025qwen25vltechnicalreport} and Qwen3-VL-8B-Instruct~\citep{yang2025qwen3} as base models. For the OMTG experiment, we follow OMTG~\citep{xu2026omtg} in using Qwen3-VL-4B, but train EGO on OMTG-46K with our event-level local advantages. Exact hyperparameters and prompts are deferred to the Appendix~\ref{app:method_details}.

\begin{table*}
\centering
\caption{\textbf{Comparison with multimodal large language models on zero-event and multi-event video temporal grounding benchmarks.}}
\label{tab:anymoment_main}
\setlength{\tabcolsep}{2pt}
\resizebox{\textwidth}{!}{%
\begin{tabular}{lcccccccccccc}
\toprule
Method & Size & \multicolumn{4}{c}{AnyMoment-HACS} & \multicolumn{4}{c}{AnyMoment-InternVid} & \multicolumn{3}{c}{QV-M2~\citep{cao2025qv-m2}} \\
\cmidrule(lr){3-6} \cmidrule(lr){7-10} \cmidrule(lr){11-13}
& & mIoU & F1@0.5 & F1@0.7 & RejF1 & mIoU & F1@0.5 & F1@0.7 & RejF1 & mIoU & F1@0.5 & F1@0.7 \\
\midrule
\multicolumn{13}{l}{{\textit{\hspace{1em} Frontier-model references}}} \\
{Seed-2.0-Lite} & {-} & {39.2} & {47.1} & {\textbf{34.4}} & {45.4} & {51.0} & {61.7} & {40.9} & {68.8} & {-} & {-} & {-} \\
{GPT-6.1-sol} & {-} & {34.4} & {39.6} & {24.9} & {\textbf{83.8}} & {54.2} & {63.1} & {48.0} & {\textbf{95.8}} & {-} & {-} & {-} \\
Gemini-3-pro & - & 38.0 & 45.3 & 32.1 & 77.1 & 55.6 & \textbf{67.6} & 47.4 & 94.3 & - & - & - \\
{Gemini-3.1-pro} & {-} & {36.2} & {41.0} & {26.2} & {78.3} & {\textbf{55.9}} & {65.2} & {\textbf{49.2}} & {92.0} & {-} & {-} & {-} \\
{Gemini-3.8-flash} & {-} & {\textbf{40.1}} & {\textbf{47.7}} & {30.7} & {80.6} & {55.1} & {63.7} & {47.6} & {95.0} & {-} & {-} & {-} \\
\midrule
\multicolumn{4}{l}{\textit{\hspace{1em} Qwen2.5-VL-7B-Instruct as base model}} \\
Qwen2.5-VL-7B-Instruct~\citep{bai2025qwen25vltechnicalreport} & 7B & 23.0 & 24.9 & 14.3 & 46.1 & 33.0 & 36.4 & 20.4 & 74.4 & 21.5 & 26.6 & 16.3 \\
VideoChat-R1.5~\citep{yan2025videochat} & 7B & 20.2 & 23.4 & 11.6 & 0.0 & 30.1 & 31.3 & 14.7 & 0.0 & 9.5 & 11.4 & 5.2 \\
Time-R1~\citep{wang2025timer1} & 7B & 21.7 & 26.7 & 15.3 & 18.4 & 34.1 & 37.7 & 21.3 & 32.1 & 25.5 & 32.2 & 22.1 \\
{Time-R1~\citep{wang2025timer1} w/ Ours Data} & {7B} & {34.6} & {40.8} & {22.1} & {61.9} & {44.6} & {43.3} & {26.9} & {78.8} & {31.9} & {37.8} & {28.6} \\
MUSEG~\citep{luo2025museg} & 7B & 33.6 & 39.5 & 23.2 & 0.0 & 40.2 & 44.3 & 24.9 & 0.7 & 31.0 & 36.2 & 26.6 \\
MUSEG~\citep{luo2025museg} w/ Ours Data & 7B & 35.3 & 41.9 & 25.7 & 24.8 & 43.5 & 47.5 & 30.7 & 55.2 & 33.4 & 38.6 & 29.3 \\
\textbf{EGO-7B (Ours)} & 7B & \textbf{41.3} & \textbf{47.9} & \textbf{31.5} & \textbf{75.4} & \textbf{50.4} & \textbf{57.6} & \textbf{42.4} & \textbf{87.1} & \textbf{38.0} & \textbf{46.0} & \textbf{32.9} \\
\midrule
\multicolumn{4}{l}{\textit{\hspace{1em} Qwen3-VL-8B-Instruct as base model}} \\
Qwen3-VL-8B-Instruct~\citep{yang2025qwen3} & 8B & 21.4 & 24.0 & 14.0 & 48.3 & 40.5 & 47.7 & 32.7 & 80.6 & 21.9 & 28.1 & 19.0 \\
TimeLens-8B~\citep{zhang2025timelens} & 8B & 20.8 & 26.6 & 16.1 & 0.0 & 33.3 & 38.3 & 21.1 & 0.0 & 27.3 & 35.1 & 25.7 \\
TimeLens2-8B~\citep{zhu2026timelens2} & 8B & 24.0 & 29.5 & 18.1 & 0.0 & 36.7 & 39.4 & 23.0 & 0.0 & 30.6 & 37.5 & 28.6 \\
\textbf{EGO-8B (Ours)} & 8B & \textbf{43.3} & \textbf{50.0} & \textbf{35.0} & \textbf{75.0} & \textbf{56.4} & \textbf{64.2} & \textbf{52.7} & \textbf{93.5}  & \textbf{42.8} & \textbf{51.9} & \textbf{36.3} \\
\bottomrule
\end{tabular}%
}
\end{table*}

\begin{table}[t]
\centering
\begin{minipage}[t]{0.54\textwidth}
\vspace{0pt}
\centering
\caption{\textbf{Comparison on the multi-event OMTG Bench.}  C-Acc is count accuracy, F1 is temporal F1, and mIoU is average temporal IoU.}
\label{tab:omtg_bench}
\setlength{\tabcolsep}{2pt}
\resizebox{\linewidth}{!}{%
\begin{tabular}{lccccc}
\toprule
Method & C-Acc & F1@0.3 & F1@0.5 & F1@0.7 & mIoU \\
\midrule
Seed-1.8 & 38.12 & 67.13 & 54.67 & 38.79 & 56.81\\
Gemini-2.5-Pro & 50.94 & 55.72 & 43.57 & 27.97 & 43.24 \\
Gemini-3-Pro & 30.63 & 58.30 & 47.75 & 29.89 & 47.63 \\
\midrule
VideoChat-R1-7B~\citep{li2025videochat} & 0.00 & 32.07 & 19.70 & 10.42 & 24.93 \\
VideoChat-R1.5-7B~\citep{yan2025videochat} & 0.31 & 28.41 & 15.53 & 9.85 & 27.96 \\
Time-R1-7B~\citep{wang2025timer1} & 0.00 & 28.94 & 18.73 & 10.00 & 24.11 \\
UniTime~\citep{unitime2025} & 0.00 & 35.27 & 30.15 & 23.58 & 37.12 \\
TimeLens-8B~\citep{zhang2025timelens} & 0.00 & 39.14 & 32.76 & 22.58 & 32.38  \\
OMTG-4B~\citep{xu2026omtg} & 55.63 & 73.46 & 65.40 & 48.96 & 61.24 \\
\midrule
\textbf{EGO-4B (Ours)} & \textbf{59.06} & \textbf{75.72} & \textbf{67.03}& \textbf{50.86} & \textbf{62.43} \\
\bottomrule
\end{tabular}%
}
\end{minipage}%
\hfill
\begin{minipage}[t]{0.44\textwidth}
\vspace{0pt}
\centering
\caption{\textbf{Zero-shot evaluation on single-event Charades-TimeLens.} \textcolor{gray}{Gray} results indicate methods trained on TimeLens data.}
\label{tab:public_cmp}
\setlength{\tabcolsep}{3pt}
\resizebox{\linewidth}{!}{%
\begin{tabular}{lccc}
\toprule
Method & tIoU & R1@0.5 & R1@0.7 \\
\midrule
\textcolor{gray}{OMTG-4B~\citep{xu2026omtg}~\tablefootnote{OMTG-4B was trained on both OMTG-46K and TimeLens-100K, whereas our EGO-4B model was trained only on OMTG-46K.}} & \textcolor{gray}{50.5} & \textcolor{gray}{58.3} & \textcolor{gray}{32.0} \\
\textcolor{gray}{TimeLens-7B~\citep{zhang2025timelens}} & \textcolor{gray}{48.8} & \textcolor{gray}{55.6} & \textcolor{gray}{28.4} \\
\textcolor{gray}{TimeLens-8B~\citep{zhang2025timelens}} & \textcolor{gray}{55.2} & \textcolor{gray}{63.0} & \textcolor{gray}{35.2 } \\
VideoChat-Flash-7B~\citep{li2024videochat} & 39.7 & 37.9 & 17.8 \\
VideoChat-R1-7B~\citep{li2025videochat} & 33.7 & 30.8 & 11.7 \\
Time-R1-7B~\citep{wang2025timer1} & 36.6 & 32.0 & 16.9 \\
Qwen2.5-VL-7B~\citep{bai2025qwen25vltechnicalreport} & 39.3 & 37.8 & 16.6 \\
Qwen3-VL-4B~\citep{yang2025qwen3} & 45.6 & 47.5 & 24.1 \\
Qwen3-VL-8B~\citep{yang2025qwen3} & 48.3 & 53.4 & 27.5 \\
\midrule
\textbf{EGO-4B (Ours)} & \textbf{49.9} & \textbf{55.8} & \textbf{31.5} \\
\bottomrule
\end{tabular}%
}
\end{minipage}
\end{table}

\subsection{Comparison with State-of-the-Art Methods}
\label{sec:main_results}

\textbf{Comparison on zero-event and multi-event benchmarks.}
(1) Table~\ref{tab:anymoment_main} shows that EGO improves localization and rejection on both AnyMoment subsets across model backbones. EGO-7B's substantially higher RejF1 than MUSEG and Time-R1 demonstrates the ability to recognize absent events. (2) EGO also transfers zero-shot to QV-M2, an independent multi-event benchmark, and achieves the best performance. (3) The comparison among {Time-R1/MUSEG w/ Ours Data}, and EGO separates the effect of our data from the effect of our method. Adding AnyMoment training data to {Time-R1 or} MUSEG consistently improves its grounding and rejection performance, while EGO achieves further gains on AnyMoment, supporting contributions from both the dataset and the method.

\textbf{Comparison on OMTG Bench.}
To separately verify EGO's effectiveness beyond AnyMoment, Table~\ref{tab:omtg_bench} compares models on multi-event OMTG Bench using the same Qwen3-VL-4B backbone. EGO outperforms OMTG-4B across all reported metrics. This is because our local advantages assign separate learning signals to individual event predictions, avoiding shared credit for correct and erroneous predictions in the same response.
The ablation below tests this mechanism more directly.

\textbf{Comparison on single-event benchmarks.}
Table~\ref{tab:public_cmp} shows that EGO-4B improves its Qwen3-VL-4B backbone on every Charades-TimeLens metric and also outperforms Time-R1, without training on TimeLens data. The gray baselines use TimeLens training data, so their results are not directly comparable as zero-shot evaluations. Although EGO is designed for AMTG, these gains show that event-wise training also benefits single-event localization.

\begin{table*}[t]
\centering

\begin{minipage}[t]{0.456\textwidth}
\vspace{0pt}
\centering
\caption{Ablation studies on the AnyMoment-InternVid dataset.}
\label{tab:ablation}
\setlength{\tabcolsep}{2pt}
\resizebox{\linewidth}{!}{%
\begin{tabular}{lcccc}
\toprule
Model & mIoU & F1@0.5 & F1@0.7 & RejF1 \\
\midrule
Univariate Sample & 49.2& 56.3& 40.3& 81.9\\
Bivariate Sample & \textbf{50.4} & \textbf{57.6 }&\textbf{ 42.4} & \textbf{87.1} \\
\midrule
Qwen2.5-VL-7B-Instruct & 33.0 & 36.4 & 20.4 & 74.4 \\
+ CoT & 42.0 & 49.1 & 33.8 & 81.4 \\
+ RL & 48.9 & 55.4 & 40.5 & 86.5 \\
+ CoT + RL & \textbf{50.4} & \textbf{57.6 }&\textbf{ 42.4} & \textbf{87.1} \\
\midrule
{w/o GT-event grouping} & {49.0} & {56.7} & {40.9} & {86.9} \\
{w/o rejection reward} & {50.4} & {57.1} & {41.7} & {85.1} \\
Local advantages only & 47.3 & 55.2& 39.8&  83.6\\
Global advantage only & 50.1 & 57.0& 41.0&  84.3\\
Global + local advantages & \textbf{50.4} & \textbf{57.6 }&\textbf{ 42.4} & \textbf{87.1} \\
\bottomrule
\end{tabular}%
}
\end{minipage}
\hfill
\begin{minipage}[t]{0.52\textwidth}
\vspace{0pt}
\centering
\caption{Detailed analysis of our local advantages on the AnyMoment-InternVid dataset.}
\label{tab:internvid_gt_count_local}
\setlength{\tabcolsep}{2pt}
\resizebox{\linewidth}{!}{%
\begin{tabular}{@{}clccc@{}}
\toprule
\# GT Events & Model & mIoU & F1@0.5 & F1@0.7 \\
\midrule
\multirow{2}{*}{1}
& Global advantage only & 59.7 & \textbf{67.5} & 49.5 \\
& Global + local advantages  & \textbf{59.7} & 66.5 & \textbf{50.2} \\
\midrule
\multirow{2}{*}{2}
& Global advantage only  & \textbf{43.9} & 50.0 & 35.7 \\
& Global + local advantages  & 43.5 & \textbf{50.7} & \textbf{37.1} \\
\midrule
\multirow{2}{*}{3}
& Global advantage only  & 42.9 & 49.1 & 34.5 \\
& Global + local advantages  & \textbf{45.5} & \textbf{53.2} & \textbf{38.1} \\
\midrule
\multirow{2}{*}{$\geq 4$}
& Global advantage only  & 38.9 & 46.6 & 29.8 \\
& Global + local advantages  & \textbf{41.6} & \textbf{52.1} & \textbf{32.1} \\
\bottomrule
\end{tabular}%
}
\end{minipage}

\end{table*}

\begin{table}[t]
\centering
\begin{minipage}[t]{0.54\textwidth}
\vspace{0pt}
\centering
\caption{{CoT ablations on AnyMoment-InternVid dataset.}}
\label{tab:cot_formats}
\setlength{\tabcolsep}{2pt}
\resizebox{\linewidth}{!}{%
\begin{tabular}{lccccc}
\toprule
{CoT format} & {mIoU} & {F1@0.5} & {F1@0.7} & {RejF1} & {Avg. CoT tokens} \\
\midrule
{No CoT} & {48.9} & {55.4} & {40.5} & {86.5} & {-} \\
{OMTG-style CoT} & {49.6} & {56.4} & {41.2} & {\textbf{87.4}} & {474} \\
{Ours CoT} & {\textbf{50.4}} & {\textbf{57.6}} & {\textbf{42.4}} & {87.1} & {\textbf{105}} \\
\bottomrule
\end{tabular}%
}
\end{minipage}%
\hfill
\begin{minipage}[t]{0.44\textwidth}
\vspace{0pt}
\centering
\caption{{Local credit assignment on AnyMoment-InternVid dataset.}}
\label{tab:local_credit_assignment}
\setlength{\tabcolsep}{2pt}
\resizebox{\linewidth}{!}{%
\begin{tabular}{lccc}
\toprule
{Local credit assignment} & {mIoU} & {F1@0.5} & {F1@0.7} \\
\midrule
{MCR-GRPO} & {49.1} & {56.8} & {41.9} \\
{TimeThink-style} & {49.0} & {56.7} & {40.9} \\
{EGO (Ours)} & {\textbf{50.4}} & {\textbf{57.6}} & {\textbf{42.4}} \\
\bottomrule
\end{tabular}%
}
\end{minipage}
\end{table}

\subsection{Ablation Studies}
\label{sec:ablation_studies}

We conduct ablations on AnyMoment-InternVid using Qwen2.5-VL-7B-Instruct as the base model.

\textbf{Effect of bivariate data sampling.}
The first block of Table~\ref{tab:ablation} shows that bivariate sampling outperforms univariate sampling on every metric. Its larger gains in F1@0.7 and RejF1 suggest that jointly considering understanding and localization difficulty primarily helps recover and localize present events more accurately, while further improving rejection.

\textbf{Effect of CoT and RL training stages.}
The second block of Table~\ref{tab:ablation} shows that CoT SFT and RL each improve the base model across all metrics, with RL alone giving the larger gains. Their combination performs best, improving localization further over RL alone. This demonstrates the effectiveness of both our occurrence-aware CoT reasoning and the RL with event-level credit assignment.

{\textbf{Effect of occurrence-specific CoT.}}
{In Table~\ref{tab:cot_formats}, we compare no CoT, OMTG-style CoT, and our occurrence-specific CoT while holding training samples, budgets, and the RL objective fixed. Our CoT outperforms both alternatives on all localization metrics. OMTG-style CoT generates dense video captions before localization, introducing descriptions unrelated to the queried event. Our CoT instead generates a specialized subquery for each matching occurrence, adding discriminative details that help distinguish repeated events. This focused reasoning improves grounding while reducing average output length from 474 to 105 tokens, lowering output-generation cost.}

\textbf{Effect of local and global advantages.}
(1) The final block of Table~\ref{tab:ablation} shows that local advantages alone do not replace the response-level supervision provided by global rewards. Local scores primarily provide event-wise temporal feedback and penalize unmatched predictions, but they do not directly enforce the required output format, the predicted event count, consistency between reasoning and the final answer, or the zero-event rejection decision. (2) Combining global and local advantages performs best overall. The breakdown by event count in Table~\ref{tab:internvid_gt_count_local} shows where local advantages matter most: performance is comparable for single-event queries, while multi-event queries benefit increasingly as the number of events grows. For a single event, a response-level advantage largely reflects that event's quality. When several events occur, correct and erroneous predictions can coexist in one response, and event-level advantages assign them distinct learning signals.

{\textbf{Effect of event-specific grouping.}}
{Table~\ref{tab:local_credit_assignment} compares different local credit assignments. MCR-GRPO~\citep{han2026creditrightbox} normalizes marginal contributions within each response, while TimeThink-style~\citep{li2026timethink} normalization compares rewards across events and rollouts. Both mix events with different difficulties, potentially favoring easy events and assigning low credit to improved predictions of harder events. EGO instead compares predictions of the same GT event across rollouts, measuring relative prediction quality within each event group. This provides more informative learning signals for difficult occurrences and yields higher performance on all localization metrics.}

{\textbf{Effect of the rejection reward.}}
{We remove only the rejection reward while keeping the same negative samples in Table~\ref{tab:ablation}. Localization performance remains comparable, but RejF1 decreases. This shows that explicitly rewarding correct rejection improves recognition of absent events beyond simply including negative samples, while maintaining localization performance on valid events.}

\begin{figure}
    \centering
    \includegraphics[width=\linewidth]{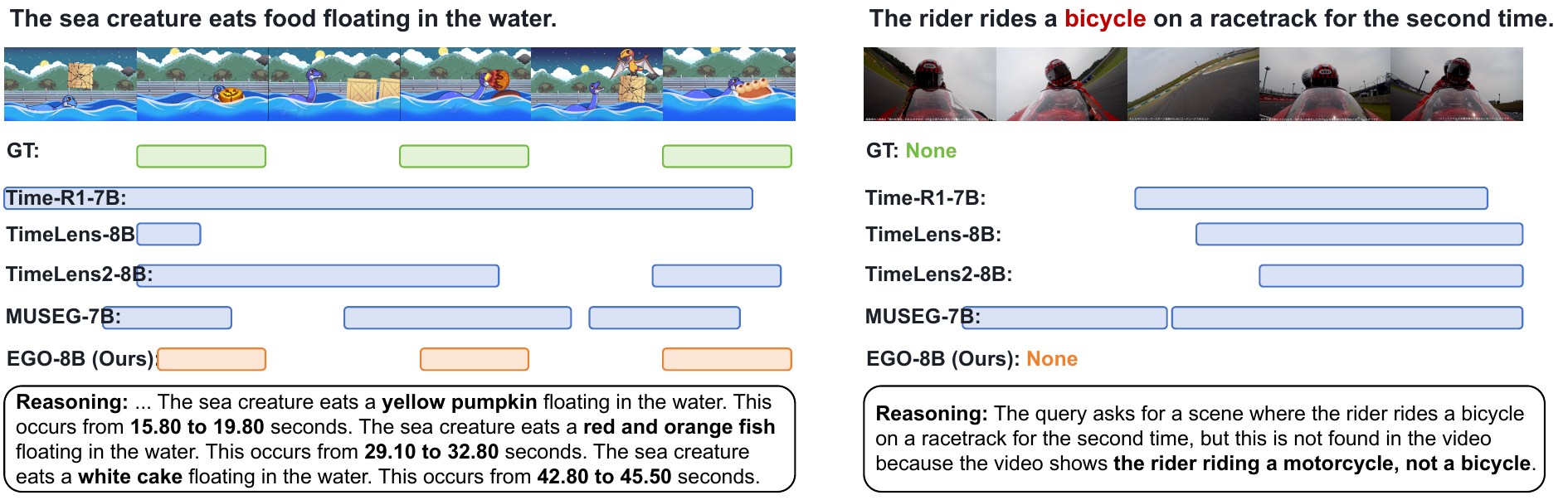}
    \caption{Qualitative visualizations on the AnyMoment-InternVid test set.}
    \label{fig:visualize}
\end{figure}

\textbf{Qualitative analysis.}
Figure~\ref{fig:visualize} provides two representative cases from AnyMoment-InternVid. For the query with three occurrences, EGO-8B recovers all three event windows and aligns them closely with the ground truth, whereas the baselines miss occurrences or merge them into overly broad intervals. For the absent-event query, EGO correctly outputs ``None'' and identifies the bicycle--motorcycle mismatch, while the other methods hallucinate temporal segments. These examples illustrate event-level training improves both multi-event grounding and zero-event rejection.

%% file: sections/6_conclusion.tex
\section{Conclusion}
We presented Any-Moment Temporal Grounding (AMTG), a formulation of video temporal grounding in which a query may correspond to zero, one, or multiple events. To support this setting, we introduced AnyMoment, a dataset that combines recurring-event localization with absent-event rejection, and Event-wise Grounding Optimization (EGO), which integrates bivariate difficulty-aware sampling, occurrence-aware reasoning, and local event-level credit assignment. Across four benchmarks, EGO consistently improves localization and rejection over baselines and transfers to unseen data. Stratified ablations further show that local advantages become more valuable as the number of target events increases, demonstrating the importance of assigning fine-grained event-level credit for reliable multi-event video temporal grounding.

%% file: sections/X_appendix.tex
\section*{Appendix Contents}
\addcontentsline{toc}{section}{Appendix Contents}
\begin{enumerate}
    \item \hyperref[app:additional_results]{Additional results and qualitative visualizations}
    \begin{enumerate}
        \item \hyperref[app:count_breakdown]{Performance by target count}
        \item \hyperref[app:frontier_breakdown]{\zmh{Frontier models performance by target count}}
        \item \hyperref[app:credit_difficulty]{\zmh{Credit assignment ablations by initial SFT performance}}
        \item \hyperref[app:extended_local_ablation]{\zmh{Local advantages ablations across datasets and backbones}}
        \item \hyperref[app:bootstrap_uncertainty]{\zmh{Uncertainty estimates}}
        \item \hyperref[app:rejection_tradeoff]{\zmh{Analysis of Rejection}}
        \item \hyperref[app:limitation]{Limitations}
        \item \hyperref[app:local_visual]{Visualization of Event-Level Credit Assignment}
        \item \hyperref[app:dataset_visualizations]{Dataset visualizations}
        \item \hyperref[app:qualitative_comparisons]{Qualitative output comparisons}
    \end{enumerate}

    \item \hyperref[app:data]{Dataset and annotation statistics}
    \begin{enumerate}
        \item \hyperref[app:split_statistics]{Train/test statistics}
        \item \hyperref[app:target_statistics]{Target-count and duration analysis}
        \item \hyperref[app:dataset_quality]{Dataset quality}
        \item \hyperref[app:semantic_coverage]{\zmh{Domain, action, and scene coverage}}
    \end{enumerate}

    \item \hyperref[app:method_details]{Method details}
    \begin{enumerate}
        \item \hyperref[app:data_partition]{Data partition and subset composition}
        \item \hyperref[app:difficulty_distribution]{Data difficulty distribution}
        \item \hyperref[app:video_input]{Video input}
        \item \hyperref[app:sft]{Supervised fine-tuning}
        \item \hyperref[app:rl]{Reinforcement learning}
        \item \hyperref[app:omtg_training]{\zmh{OMTG training configuration}}
        \item \hyperref[app:global_rewards]{Global reward definitions}
    \end{enumerate}
    \item \hyperref[app:evaluation_metrics]{Evaluation metrics}
    \item \hyperref[app:prompts]{Prompts}
    \begin{enumerate}
        \item \hyperref[app:data_collection_prompts]{Prompts for data collection}
        \item \hyperref[app:cotrl]{Prompts for CoT data construction}
        \item \hyperref[app:ego_prompt]{Training and test prompt for EGO}
        \item \hyperref[app:baselines]{Test prompt for other baselines}
    \end{enumerate}
\end{enumerate}

\section{Additional Results and Qualitative Visualizations}
\label{app:additional_results}

\subsection{Performance by Target Count}
\label{app:count_breakdown}

We further analyze model performance with respect to the number of ground-truth target segments. We report \emph{exact count accuracy} to evaluate whether a model predicts the correct number of event occurrences, and F1@0.5 to jointly assess the completeness and temporal accuracy of the predicted segments. For zero-target queries, exact count accuracy corresponds to the correct-rejection rate, while F1@0.5 is reported only for queries containing at least one target event.

\begin{table}[H]
\centering
\caption{Exact count accuracy (\%) grouped by the number of ground-truth (GT) segments. ``All'' denotes the overall accuracy across all target counts. Bold denotes the best result within each base-model family.}
\label{tab:count_accuracy_by_gt}
\setlength{\tabcolsep}{2.5pt}
\scalebox{0.9}{%
\begin{tabular}{lrrrrrr|rrrrrr}
\toprule
Method & \multicolumn{6}{c|}{AnyMoment-HACS} & \multicolumn{6}{c}{AnyMoment-InternVid} \\
\cmidrule(lr){2-7}\cmidrule(lr){8-13}
& GT=0 & GT=1 & GT=2 & GT=3 & GT$\geq$4 & All & GT=0 & GT=1 & GT=2 & GT=3 & GT$\geq$4 & All \\
\midrule
\# Samples & 405 & 265 & 869 & 512 & 1,149 & 3,200 & 1,112 & 788 & 800 & 200 & 100 & 3,000 \\
\midrule
\multicolumn{13}{l}{\textit{Qwen2.5-VL-7B-Instruct as base model}} \\
Qwen2.5-VL-7B & 30.1 & 26.8 & 50.7 & 11.3 & 6.8 & 24.1 & 59.9 & 55.7 & 55.4 & 19.5 & 15.0 & 53.4 \\
VideoChat-R1.5-7B & 0.0 & 58.5 & 33.9 & 11.3 & 3.0 & 17.0 & 0.0 & 63.8 & 42.8 & 14.0 & 8.0 & 29.4 \\
Time-R1-7B & 10.1 & \textbf{100.0} & 2.4 & 2.0 & 3.0 & 11.6 & 19.2 & \textbf{100.0} & 2.1 & 5.0 & 10.0 & 34.6 \\
MUSEG-7B & 0.0 & 71.3 & 22.8 & \textbf{43.0} & 11.0 & 22.9 & 0.4 & 77.2 & 38.8 & \textbf{46.5} & 24.0 & 34.6 \\
\textbf{EGO-7B} & \textbf{63.0} & 84.9 & \textbf{59.1} & 34.4 & \textbf{13.7} & \textbf{41.5} & \textbf{78.7} & 84.0 & \textbf{55.5} & 38.0 & \textbf{29.0} & \textbf{69.5} \\
\midrule
\multicolumn{13}{l}{\textit{Qwen3-VL-8B-Instruct as base model}} \\
Qwen3-VL-8B & 32.1 & 86.4 & 10.4 & 11.3 & 8.0 & 18.7 & 83.1 & 96.6 & 17.5 & 22.5 & 23.0 & 63.1 \\
TimeLens-8B & 0.0 & 95.5 & 1.0 & 1.4 & 1.7 & 9.0 & 0.0 & 95.2 & 1.4 & 5.0 & 6.0 & 25.9 \\
TimeLens2-8B & 0.0 & \textbf{98.5} & 6.4 & 3.5 & 2.2 & 11.4 & 0.0 & \textbf{99.7} & 9.4 & 8.5 & 4.0 & 29.4 \\
\textbf{EGO-8B} & \textbf{63.0} & 76.2 & \textbf{43.6} & \textbf{36.9} & \textbf{18.5} & \textbf{38.7} & \textbf{89.1} & 83.1 & \textbf{50.2} & \textbf{47.5} & \textbf{33.0} & \textbf{72.5} \\
\bottomrule
\end{tabular}%
}
\end{table}
\begin{table}[H]
\centering
\caption{F1@0.5 (\%) grouped by the number of ground-truth (GT) segments. ``All'' denotes the overall F1@0.5 across all non-zero-target queries. Zero-target queries are omitted from the stratified results because temporal localization is undefined for them. Bold denotes the best result within each base-model family.}
\label{tab:f1_by_gt}
\setlength{\tabcolsep}{3pt}
\scalebox{0.9}{%
\begin{tabular}{lrrrrr|rrrrr}
\toprule
Method & \multicolumn{5}{c|}{AnyMoment-HACS} & \multicolumn{5}{c}{AnyMoment-InternVid} \\
\cmidrule(lr){2-6}\cmidrule(lr){7-11}
& GT=1 & GT=2 & GT=3 & GT$\geq$4 & All
& GT=1 & GT=2 & GT=3 & GT$\geq$4 & All \\
\midrule
\multicolumn{11}{l}{\textit{Qwen2.5-VL-7B-Instruct as base model}} \\
Qwen2.5-VL-7B
& 41.8 & 33.7 & 22.6 & 15.4 & 24.9
& 45.8 & 30.0 & 30.9 & 25.3 & 36.4 \\
VideoChat-R1.5-7B
& 50.9 & 31.7 & 21.7 & 11.6 & 23.4
& 42.5 & 25.0 & 20.4 & 14.4 & 31.3 \\
Time-R1-7B
& 64.5 & 39.2 & 21.2 & 10.9 & 26.7
& 55.6 & 27.3 & 20.8 & 14.4 & 37.7 \\
MUSEG-7B
& 56.9 & 47.5 & 39.9 & 29.2 & 39.5
& 52.7 & 39.3 & 37.9 & 31.3 & 44.3 \\
\textbf{EGO-7B}
& \textbf{66.7} & \textbf{55.7} & \textbf{49.9} & \textbf{36.8} & \textbf{47.9}
& \textbf{66.5} & \textbf{50.7} & \textbf{53.2} & \textbf{52.1} & \textbf{57.6} \\
\midrule
\multicolumn{11}{l}{\textit{Qwen3-VL-8B-Instruct as base model}} \\
Qwen3-VL-8B
& 53.5 & 26.6 & 22.2 & 20.6 & 24.0
& 64.0 & 36.0 & 38.9 & 30.3 & 47.7 \\
TimeLens-8B
& 62.5 & 36.6 & 22.0 & 12.7 & 26.6
& 55.0 & 29.6 & 18.9 & 14.9 & 38.3 \\
TimeLens2-8B
& \textbf{75.3} & 44.5 & 21.8 & 10.0 & 29.5
& 64.4 & 24.2 & 16.2 & 9.6 & 39.4 \\
\textbf{EGO-8B}
& 60.1 & \textbf{51.1} & \textbf{51.9} & \textbf{46.0} & \textbf{50.0}
& \textbf{72.0} & \textbf{57.3} & \textbf{64.0} & \textbf{59.6} & \textbf{64.2} \\
\bottomrule
\end{tabular}%
}
\end{table}

As shown in Table~\ref{tab:count_accuracy_by_gt}, both EGO variants achieve the highest overall exact count accuracy within their respective base-model families on both datasets. Several existing methods perform particularly well when GT=1 but degrade substantially for zero-target and multi-target queries. For example, Time-R1 and TimeLens2 achieve nearly perfect count accuracy for single-target queries, yet their performance drops sharply as the number of target events increases. This suggests that these methods retain a strong bias toward predicting a single segment. In contrast, EGO maintains substantially more balanced performance across different target counts, including zero-target queries.

The advantage of EGO becomes more pronounced when considering temporal localization quality. As shown in Table~\ref{tab:f1_by_gt}, EGO consistently improves F1@0.5 as the number of target events increases. For GT$\geq4$, EGO-7B surpasses the strongest competing method by 7.6 points on AnyMoment-HACS and 20.8 points on AnyMoment-InternVid, while EGO-8B improves by 25.4 and 29.3 points, respectively. Although exact counting remains challenging for densely repeated events, particularly on AnyMoment-HACS, these results demonstrate that EGO is substantially more effective at recovering multiple event occurrences while maintaining accurate temporal localization.

\subsection{\zmh{Frontier Models Performance by Target Count}}
\label{app:frontier_breakdown}

\zmh{We separate single- and multi-event samples to assess whether strong general-purpose models resolve repeated-event localization, beyond grounding one matching occurrence. Tables~\ref{tab:frontier_single} and~\ref{tab:frontier_multi} compare frontier models with EGO-8B and MUSEG-7B, the strongest prior grounding baseline in Table~\ref{tab:anymoment_main}.}

\begin{table}[H]
\centering
\caption{\zmh{Single-event localization of frontier models.}}
\label{tab:frontier_single}
\setlength{\tabcolsep}{2pt}
\scalebox{0.9}{%
\begin{tabular}{lcccccc}
\toprule
\zmh{Method} & \multicolumn{3}{c}{\zmh{AnyMoment-HACS}} & \multicolumn{3}{c}{\zmh{AnyMoment-InternVid}} \\
\cmidrule(lr){2-4}\cmidrule(lr){5-7}
\zmh{} & \zmh{mIoU} & \zmh{F1@0.5} & \zmh{F1@0.7} & \zmh{mIoU} & \zmh{F1@0.5} & \zmh{F1@0.7} \\
\midrule
\zmh{Seed-2.0-Lite} & \zmh{58.8} & \zmh{66.5} & \zmh{\textbf{52.2}} & \zmh{62.5} & \zmh{73.3} & \zmh{51.0} \\
\zmh{GPT-6.1-sol} & \zmh{55.4} & \zmh{60.3} & \zmh{42.3} & \zmh{66.9} & \zmh{74.5} & \zmh{60.3} \\
Gemini-3-pro & 59.2 & 65.2 & 50.4 & 64.9 &\textbf{ 79.0} & 57.0 \\
\zmh{Gemini-3.1-pro} & \zmh{57.6} & \zmh{57.7} & \zmh{46.1} & \zmh{66.9} & \zmh{72.2} & \zmh{57.4} \\
\zmh{Gemini-3.8-flash} & \zmh{\textbf{63.4}} & \zmh{\textbf{69.2}} & \zmh{50.0} & \zmh{\textbf{67.9}} & \zmh{76.4} & \zmh{\textbf{60.8}} \\
\zmh{MUSEG-7B} & \zmh{48.5} & \zmh{56.9} & \zmh{34.4} & \zmh{47.6} & \zmh{52.7} & \zmh{29.4} \\
\zmh{EGO-8B (Ours)} & \zmh{55.0} & \zmh{60.1} & \zmh{44.9} & \zmh{64.5} & \zmh{72.0} & \zmh{59.0} \\
\bottomrule
\end{tabular}%
}
\end{table}

\begin{table}[H]
\centering
\caption{\zmh{Multi-event localization of frontier models.}}
\label{tab:frontier_multi}
\setlength{\tabcolsep}{2pt}
\scalebox{0.9}{%
\begin{tabular}{lcccccc}
\toprule
\zmh{Method} & \multicolumn{3}{c}{\zmh{AnyMoment-HACS}} & \multicolumn{3}{c}{\zmh{AnyMoment-InternVid}} \\
\cmidrule(lr){2-4}\cmidrule(lr){5-7}
\zmh{} & \zmh{mIoU} & \zmh{F1@0.5} & \zmh{F1@0.7} & \zmh{mIoU} & \zmh{F1@0.5} & \zmh{F1@0.7} \\
\midrule
\zmh{Seed-2.0-Lite} & \zmh{37.2} & \zmh{45.1} & \zmh{32.5} & \zmh{42.7} & \zmh{53.4} & \zmh{33.6} \\
\zmh{GPT-6.1-sol} & \zmh{32.3} & \zmh{37.5} & \zmh{23.1} & \zmh{45.1} & \zmh{54.9} & \zmh{39.1} \\
Gemini-3-pro & 35.8 & 43.2 & 30.2 & 49.0 & 59.5 & 40.6 \\
\zmh{Gemini-3.1-pro} & \zmh{34.0} & \zmh{39.3} & \zmh{24.2} & \zmh{48.0} & \zmh{\textbf{60.2}} & \zmh{43.3} \\
\zmh{Gemini-3.8-flash} & \zmh{37.7} & \zmh{45.5} & \zmh{28.7} & \zmh{45.9} & \zmh{54.7} & \zmh{38.2} \\
\zmh{MUSEG-7B} & \zmh{32.1} & \zmh{37.7} & \zmh{22.0} & \zmh{34.8} & \zmh{38.3} & \zmh{21.7} \\
\zmh{EGO-8B (Ours)} & \zmh{\textbf{42.0}} & \zmh{\textbf{49.0}} & \zmh{\textbf{34.0}} & \zmh{\textbf{50.6}} & \zmh{58.7} & \zmh{\textbf{48.2}} \\
\bottomrule
\end{tabular}%
}
\end{table}

\zmh{Frontier models perform strongly on single-event samples, while EGO-8B also improves over MUSEG-7B on all three localization metrics in both datasets. This shows that general-purpose models already have substantial ability to recognize and ground an individual event; AnyMoment's difficulty extends beyond this setting.}

\zmh{For multi-event samples, all frontier models have lower localization scores than on single-event samples. EGO-8B has higher mIoU and F1@0.7 than these references on both datasets.  This comparison highlights complete multi-event localization as a remaining challenge for general-purpose models.}

\subsection{\zmh{Credit Assignment Ablations by Initial SFT Performance}}
\label{app:credit_difficulty}

\zmh{To examine whether GT-event grouping helps difficult localizations, we stratify test samples by the SFT model's F1@0.5 before RL. Table~\ref{tab:credit_by_difficulty} breaks down the controlled comparison in Table~\ref{tab:local_credit_assignment}, with the same SFT checkpoint, training data, and budgets and only local credit assignment changed. This tests the motivation for grouping: predictions of harder events should be compared with alternatives for the same event, rather than penalized for having lower absolute rewards than easier events.}

\begin{table}[H]
\centering
\caption{\zmh{Local credit assignment by initial SFT F1@0.5 on AnyMoment-InternVid.}}
\label{tab:credit_by_difficulty}
\setlength{\tabcolsep}{2pt}
\scalebox{0.9}{%
\begin{tabular}{llccc}
\toprule
\zmh{SFT F1@0.5} & \zmh{Local credit assignment} & \zmh{mIoU} & \zmh{F1@0.5} & \zmh{F1@0.7} \\
\midrule
\zmh{$<0.3$} & \zmh{MCR-GRPO} & \zmh{32.2} & \zmh{30.9} & \zmh{18.8} \\
\zmh{$<0.3$} & \zmh{TimeThink-style} & \zmh{31.5} & \zmh{29.9} & \zmh{17.6} \\
\zmh{$<0.3$} & \zmh{EGO (Ours)} & \zmh{\textbf{33.8}} & \zmh{\textbf{33.8}} & \zmh{\textbf{19.6}} \\
\zmh{$[0.3,0.7]$} & \zmh{MCR-GRPO} & \zmh{45.2} & \zmh{56.8} & \zmh{39.5} \\
\zmh{$[0.3,0.7]$} & \zmh{TimeThink-style} & \zmh{45.3} & \zmh{\textbf{56.9}} & \zmh{38.7} \\
\zmh{$[0.3,0.7]$} & \zmh{EGO (Ours)} & \zmh{\textbf{45.9}} & \zmh{56.4} & \zmh{\textbf{40.0}} \\
\zmh{$>0.7$} & \zmh{MCR-GRPO} & \zmh{70.5} & \zmh{85.2} & \zmh{69.0} \\
\zmh{$>0.7$} & \zmh{TimeThink-style} & \zmh{71.0} & \zmh{\textbf{86.0}} & \zmh{68.0} \\
\zmh{$>0.7$} & \zmh{EGO (Ours)} & \zmh{\textbf{71.8}} & \zmh{84.7} & \zmh{\textbf{69.2}} \\
\bottomrule
\end{tabular}%
}
\end{table}

\zmh{GT-event grouping achieves the best mIoU and F1@0.7 in every difficulty group, with the largest F1@0.5 gains in the lowest-SFT-performance group. These results support using a shared GT event as the reference for local advantage estimation, so that improvements on difficult occurrences receive useful credit.}

\subsection{\zmh{Local Advantages Ablations Across Datasets and Backbones}}
\label{app:extended_local_ablation}

\zmh{To test whether local advantages remain effective beyond one dataset and backbone, we extend the global-only ablation to QV-M2, OMTG Bench, and Qwen3-VL. Within each comparison in Table~\ref{tab:extended_local_ablation}, initialization, training samples, and optimization settings are held fixed, and only local advantages are removed. }

\begin{table}[H]
\centering
\caption{\zmh{Ablations of local advantages across datasets and backbones.}}
\label{tab:extended_local_ablation}
\setlength{\tabcolsep}{2pt}
\scalebox{0.9}{%
\begin{tabular}{llccc}
\toprule
\zmh{Dataset / model} & \zmh{Local advantages} & \zmh{mIoU} & \zmh{F1@0.5} & \zmh{F1@0.7} \\
\midrule
\zmh{AnyMoment-InternVid (Qwen2.5-VL-7B)} & \zmh{w/o} & \zmh{50.12} & \zmh{57.06} & \zmh{41.00} \\
\zmh{AnyMoment-InternVid (Qwen2.5-VL-7B)} & \zmh{w/ (Ours)} & \zmh{\textbf{50.35}} & \zmh{\textbf{57.65}} & \zmh{\textbf{42.39}} \\
\zmh{QV-M2 (Qwen2.5-VL-7B)} & \zmh{w/o} & \zmh{37.66} & \zmh{44.73} & \zmh{32.12} \\
\zmh{QV-M2 (Qwen2.5-VL-7B)} & \zmh{w/ (Ours)} & \zmh{\textbf{38.01}} & \zmh{\textbf{45.95}} & \zmh{\textbf{32.93}} \\
\zmh{AnyMoment-InternVid (Qwen3-VL-8B)} & \zmh{w/o} & \zmh{55.16} & \zmh{63.65} & \zmh{49.59} \\
\zmh{AnyMoment-InternVid (Qwen3-VL-8B)} & \zmh{w/ (Ours)} & \zmh{\textbf{56.40}} & \zmh{\textbf{64.25}} & \zmh{\textbf{52.70}} \\
\zmh{QV-M2 (Qwen3-VL-8B)} & \zmh{w/o} & \zmh{41.92} & \zmh{51.23} & \zmh{35.97} \\
\zmh{QV-M2 (Qwen3-VL-8B)} & \zmh{w/ (Ours)} & \zmh{\textbf{42.81}} & \zmh{\textbf{51.87}} & \zmh{\textbf{36.32}} \\
\zmh{OMTG Bench (Qwen3-VL-4B)} & \zmh{w/o} & \zmh{61.86} & \zmh{65.36} & \zmh{48.41} \\
\zmh{OMTG Bench (Qwen3-VL-4B)} & \zmh{w/ (Ours)} & \zmh{\textbf{62.43}} & \zmh{\textbf{67.03}} & \zmh{\textbf{50.86}} \\
\bottomrule
\end{tabular}%
}
\end{table}

\zmh{Adding local advantages improves F1@0.5 and F1@0.7 in every reported configuration, including zero-shot transfer to QV-M2. The gains on OMTG with direct-answer supervision show that the optimization contributes even without our CoT. Its larger F1@0.5 improvement is consistent with every OMTG sample containing at least two GT events, where a shared response-level advantage cannot distinguish correct and erroneous predictions. The improvements across Qwen2.5 and Qwen3 support applying event-level feedback across backbones.}

\subsection{\zmh{Uncertainty Estimates}}
\label{app:bootstrap_uncertainty}

\zmh{To assess the reliability of the event-count gains in Table~\ref{tab:internvid_gt_count_local}, we use paired bootstrap to estimate uncertainty on AnyMoment-InternVid. Table~\ref{tab:local_bootstrap} reports subgroup sizes and performance gains with 95\% percentile intervals, allowing us to examine whether the benefit of local feedback is consistent within each event-count group.}

\begin{table}[H]
\centering
\caption{\zmh{Local-advantage gains and 95\% bootstrap intervals for the event-count breakdown in Table~\ref{tab:internvid_gt_count_local}. The backbone is Qwen2.5-VL-7B.}}
\label{tab:local_bootstrap}
\setlength{\tabcolsep}{2pt}
\scalebox{0.9}{%
\begin{tabular}{ccccc}
\toprule
\zmh{GT events} & \zmh{\# Samples} & \zmh{$\Delta$mIoU [95\% CI]} & \zmh{$\Delta$F1@0.5 [95\% CI]} & \zmh{$\Delta$F1@0.7 [95\% CI]} \\
\midrule
\zmh{1} & \zmh{788} & \zmh{$+0.01[-1.22,+1.26]$} & \zmh{$-0.99[-3.26,+1.39]$} & \zmh{$+0.70[-1.68,+3.11]$} \\
\zmh{2} & \zmh{800} & \zmh{$-0.46[-1.53,+0.61]$} & \zmh{$+0.67[-1.23,+2.59]$} & \zmh{$+1.40[-0.47,+3.28]$} \\
\zmh{3} & \zmh{200} & \zmh{$+2.66[+0.92,+4.43]$} & \zmh{$+4.09[+1.26,+7.08]$} & \zmh{$+3.56[+0.14,+7.07]$} \\
\zmh{$\geq4$} & \zmh{100} & \zmh{$+2.73[+0.02,+5.35]$} & \zmh{$+5.48[+0.98,+9.89]$} & \zmh{$+2.32[-1.54,+6.23]$} \\
\bottomrule
\end{tabular}%
}
\end{table}

\zmh{A larger positive gain indicates a larger improvement; interval width describes uncertainty, and an interval entirely above zero supports a positive gain. For samples with three or at least four events, both the mIoU and F1@0.5 intervals are entirely positive. This supports the benefit of event-level feedback when correct and incorrect occurrences coexist in one response.}

\subsection{\zmh{Analysis of Rejection}}
\label{app:rejection_tradeoff}

\zmh{To assess whether recognizing absent events comes at a cost to retrieving valid events, Tables~\ref{tab:reject_hacs} and~\ref{tab:reject_internvid} report rejection precision, recall, and F1 together with false-rejection rates for single- and multi-event samples. A false rejection is an empty prediction for a sample whose GT set is nonempty.}

\begin{table}[H]
\centering
\caption{\zmh{Rejection and localization analysis on AnyMoment-HACS.}}
\label{tab:reject_hacs}
\setlength{\tabcolsep}{2pt}
\scalebox{0.9}{%
\begin{tabular}{lcccccc}
\toprule
\zmh{Method} & \zmh{RejP} & \zmh{RejR} & \zmh{RejF1} & \zmh{\makecell{FR\\(single)}} & \zmh{\makecell{FR\\(multi)}} & \zmh{mIoU} \\
\midrule
\zmh{Time-R1-7B} & \zmh{100.00} & \zmh{10.12} & \zmh{18.39} & \zmh{0.00} & \zmh{0.00} & \zmh{21.70} \\
\zmh{MUSEG-7B} & \zmh{0.00} & \zmh{0.00} & \zmh{0.00} & \zmh{0.00} & \zmh{0.00} & \zmh{33.60} \\
\zmh{EGO-7B (Ours)} & \zmh{94.10} & \zmh{62.96} & \zmh{75.44} & \zmh{0.75} & \zmh{0.57} & \zmh{41.30} \\
\zmh{TimeLens2-8B} & \zmh{0.00} & \zmh{0.00} & \zmh{0.00} & \zmh{0.00} & \zmh{0.00} & \zmh{24.01} \\
\zmh{EGO-8B (Ours)} & \zmh{92.73} & \zmh{62.96} & \zmh{75.00} & \zmh{1.13} & \zmh{0.69} & \zmh{43.33} \\
\bottomrule
\end{tabular}%
}
\end{table}

\begin{table}[H]
\centering
\caption{\zmh{Rejection and localization analysis on AnyMoment-InternVid.}}
\label{tab:reject_internvid}
\setlength{\tabcolsep}{2pt}
\scalebox{0.9}{%
\begin{tabular}{lcccccc}
\toprule
\zmh{Method} & \zmh{RejP} & \zmh{RejR} & \zmh{RejF1} & \zmh{\makecell{FR\\(single)}} & \zmh{\makecell{FR\\(multi)}} & \zmh{mIoU} \\
\midrule
\zmh{Time-R1-7B} & \zmh{99.53} & \zmh{19.15} & \zmh{32.13} & \zmh{0.00} & \zmh{0.09} & \zmh{34.09} \\
\zmh{MUSEG-7B} & \zmh{100.00} & \zmh{0.36} & \zmh{0.72} & \zmh{0.00} & \zmh{0.00} & \zmh{40.16} \\
\zmh{EGO-7B (Ours)} & \zmh{97.44} & \zmh{78.69} & \zmh{87.06} & \zmh{1.52} & \zmh{1.00} & \zmh{50.35} \\
\zmh{TimeLens2-8B} & \zmh{0.00} & \zmh{0.00} & \zmh{0.00} & \zmh{0.00} & \zmh{0.00} & \zmh{36.73} \\
\zmh{EGO-8B (Ours)} & \zmh{98.41} & \zmh{89.12} & \zmh{93.53} & \zmh{1.27} & \zmh{0.55} & \zmh{56.40} \\
\bottomrule
\end{tabular}%
}
\end{table}

\zmh{EGO improves rejection F1 and mIoU over the listed grounding baselines while keeping multi-event false rejection at most 1\%. The high rejection precision indicates that most empty predictions correspond to genuinely absent events. Occasional false rejection does not erase EGO's multi-event localization gains: its multi-event mIoU remains higher than Time-R1, MUSEG, and TimeLens2 on both sources. These results show that learning to reject absent events can coexist with stronger retrieval of valid repeated occurrences.}

\subsection{Limitations} 
\label{app:limitation}

Despite the improvements brought by EGO, multi-event grounding remains challenging, particularly when the queried event occurs many times.
As shown in Table~\ref{tab:count_accuracy_by_gt}, exact count accuracy decreases substantially as the number of target events increases.
A similar trend can be observed in temporal localization (Table~\ref{tab:f1_by_gt}), indicating that completely recovering many repeated occurrences remains difficult even with event-level optimization.
Moreover, supporting zero-event rejection introduces a trade-off for single-event queries.
EGO may occasionally reject a query whose target is actually present, resulting in slightly lower counting or localization performance on some single-event subsets than methods specifically optimized under the assumption that a target segment always exists.
Developing more reliable occurrence counting and better calibrated rejection is therefore an important direction for future work.

\subsection{Visualization of Event-Level Credit Assignment}
\label{app:local_visual}
\label{sec:adv_visualization}

\begin{figure}[htbp]
\centering
\begin{subfigure}{\textwidth}
    \centering
    \includegraphics[width=\textwidth]{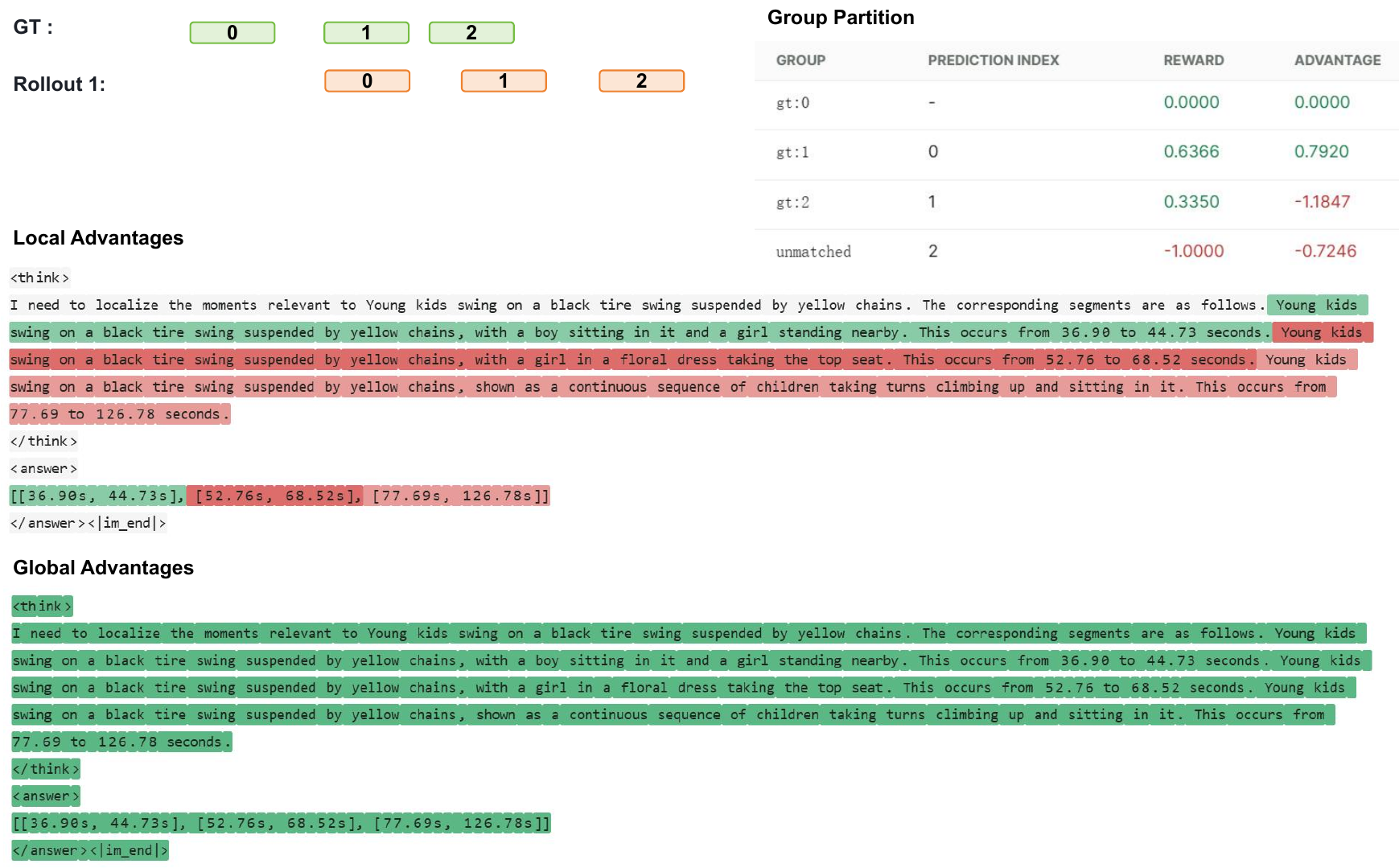}
    \caption{Rollout 1.}
    \label{fig:sub12}
\end{subfigure}
\hfill
\begin{subfigure}{\textwidth}
    \centering
    \includegraphics[width=\textwidth]{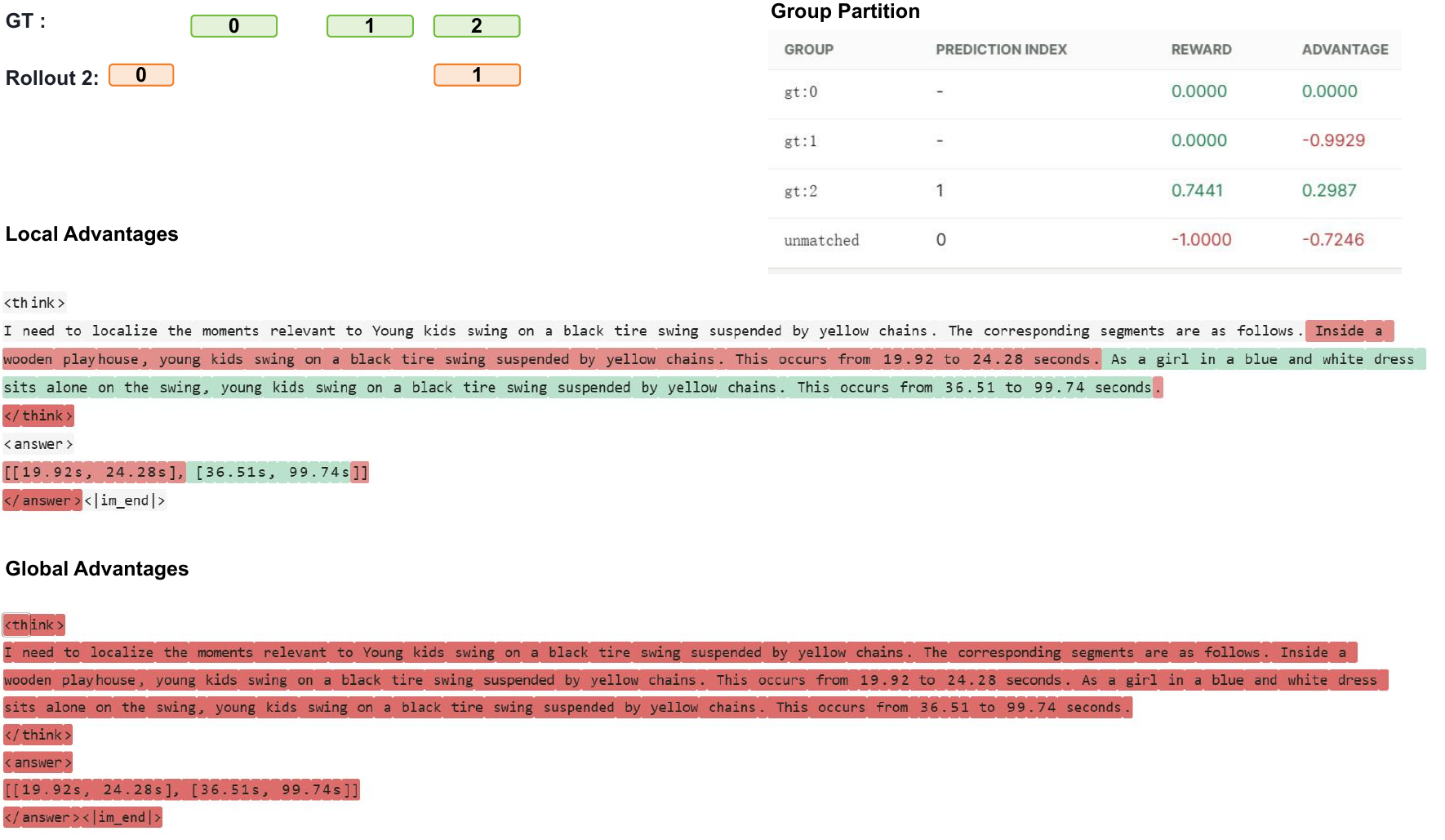}
    \caption{Rollout 2.}
    \label{fig:sub22}
\end{subfigure}

\caption{
Visualization of event-level credit assignment for two different rollouts of the same training sample.
Green denotes positive advantages, whose corresponding tokens are reinforced, while red denotes negative advantages, whose tokens are penalized.
}
\label{fig:adv_visualize}
\end{figure}

Figure~\ref{fig:adv_visualize} further illustrates how our event-level credit assignment provides fine-grained supervision within individual rollouts.
The two examples are different rollouts sampled from the same training instance.
As shown in Figure~\ref{fig:adv_visualize}, the local advantages can simultaneously reinforce a well-localized event prediction while penalizing inaccurate or unmatched predictions in the same response.
In contrast, the global advantage assigns a single learning signal to the whole rollout and therefore cannot distinguish good and bad event predictions within that response.
The unmatched extra prediction receives a negative local advantage, while the correctly localized prediction is positively reinforced.
Meanwhile, when a ground-truth occurrence is missed, there is no corresponding prediction token to which its learning signal can be assigned.
We therefore assign the negative advantage of the missed occurrence to the response-termination tokens, i.e., \texttt{</think>} and \texttt{</answer>}, as shown in Figure~\ref{fig:adv_visualize} (b).
This explicitly penalizes premature termination when valid occurrences remain unpredicted, encouraging the model to continue generating until all target events are covered.

\subsection{Dataset Visualizations}
\label{app:dataset_visualizations}

\begin{figure}[htbp]
    \centering

    \begin{subfigure}{\textwidth}
        \centering
        \includegraphics[width=\textwidth]{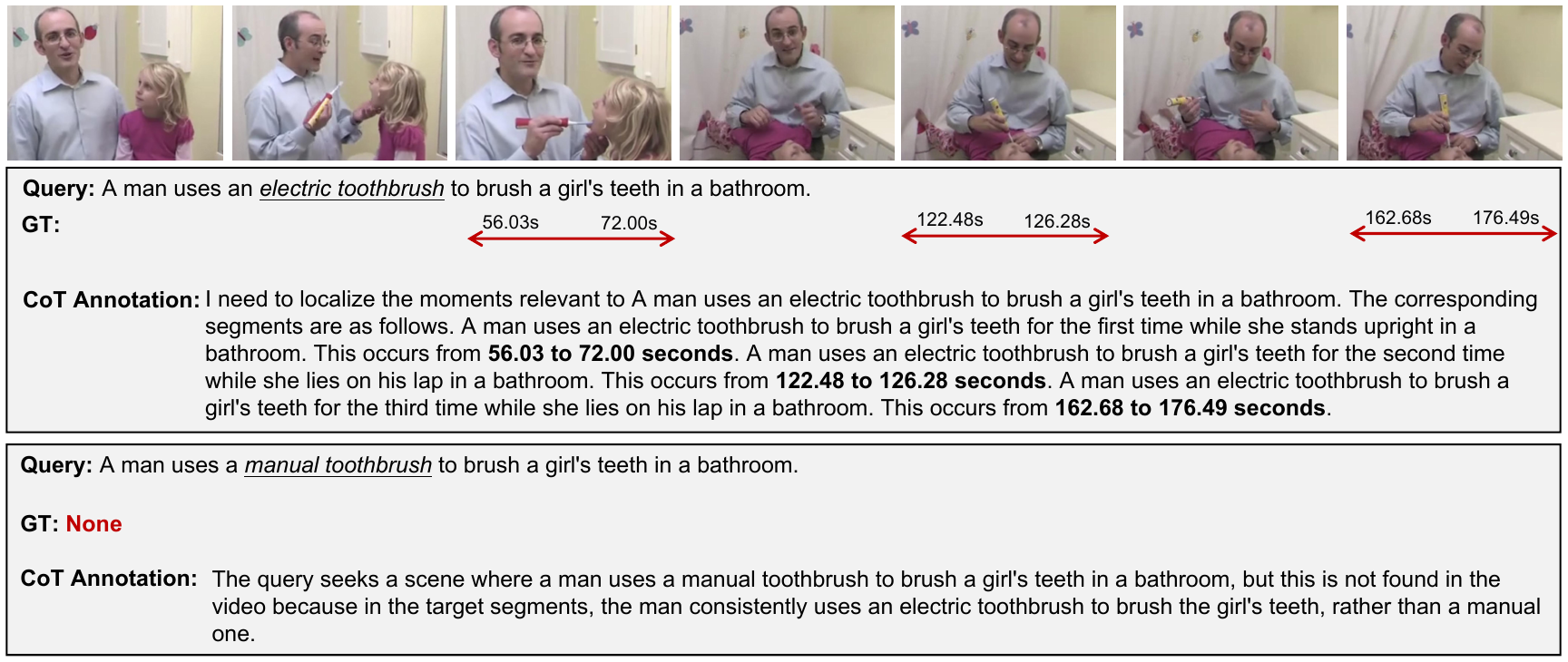}
        \caption{Visualization of our AnyMoment-HACS data.}
        \label{fig:sub1}
    \end{subfigure}
    \hfill
    \begin{subfigure}{\textwidth}
        \centering
        \includegraphics[width=\textwidth]{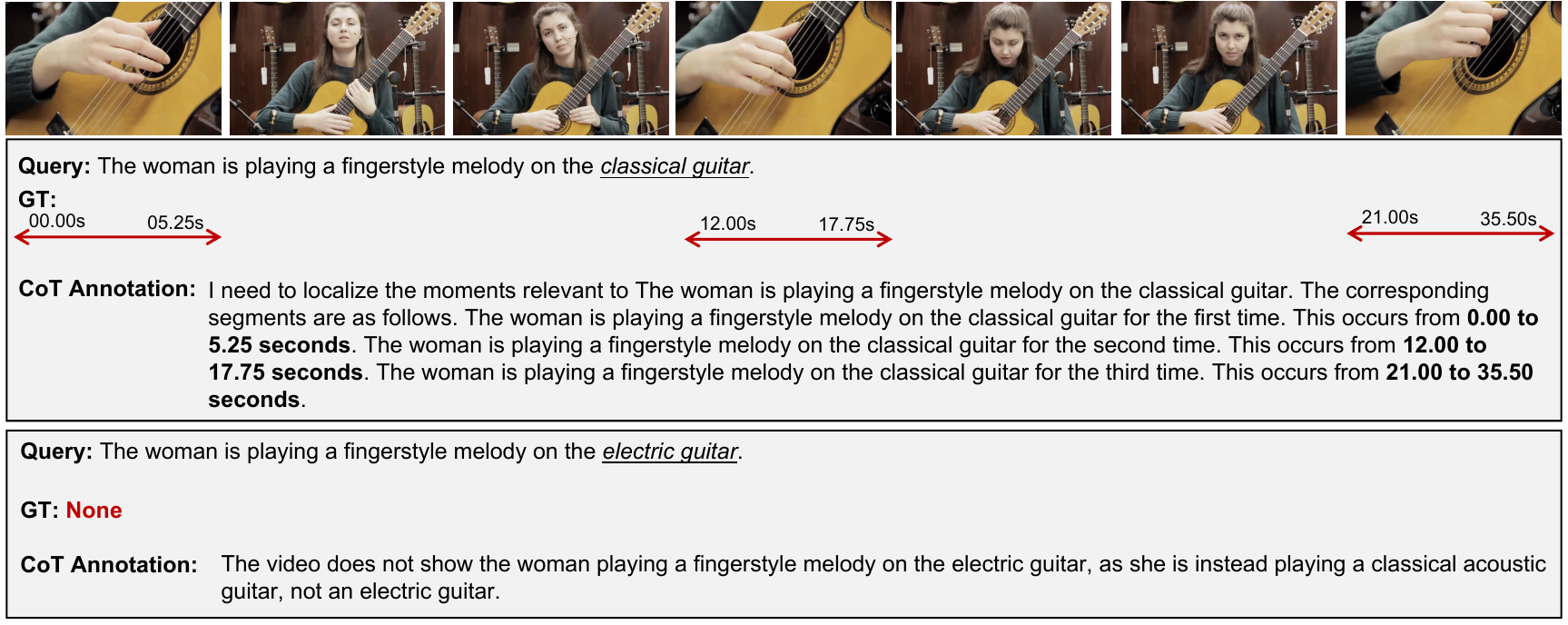}
        \caption{Visualization of our AnyMoment-InternVid data.}
        \label{fig:sub2}
    \end{subfigure}

    \caption{Dataset visualizations.}
    \label{fig:main}
\end{figure}

As illustrated in Figure~\ref{fig:main}, the AnyMoment dataset demonstrates two core characteristics: grounding any number of matching events and fine-grained visual disambiguation (rejection) capabilities. Taking the AnyMoment-HACS example, for a positive query ("electric toothbrush"), the dataset annotates all three non-contiguous occurrence intervals and provides high-quality structured Chain-of-Thought (CoT) annotations. The CoT uses specific visual context (e.g., the girl's posture changing from "stands upright" to "lies on his lap") to generate discriminative subqueries for individual occurrences before localizing them. This turns multi-event search into occurrence-specific localization steps.

More importantly, for negative queries containing subtle semantic substitutions (e.g., replacing "electric toothbrush" with "manual toothbrush", or "classical guitar" with "electric guitar"), the ground truth (GT) is strictly set to None. In these cases, the CoT annotation explicitly articulates the specific reasons why the video content mismatches the text query. This design forces the model to base its rejection decisions on genuine visual evidence rather than relying on linguistic priors, thereby effectively mitigating grounding hallucinations in fine-grained scenarios.

\subsection{Qualitative Output Comparisons}
\label{app:qualitative_comparisons}

\begin{figure}[htbp]
    \centering

    \begin{subfigure}{\textwidth}
        \centering
        \includegraphics[width=\textwidth]{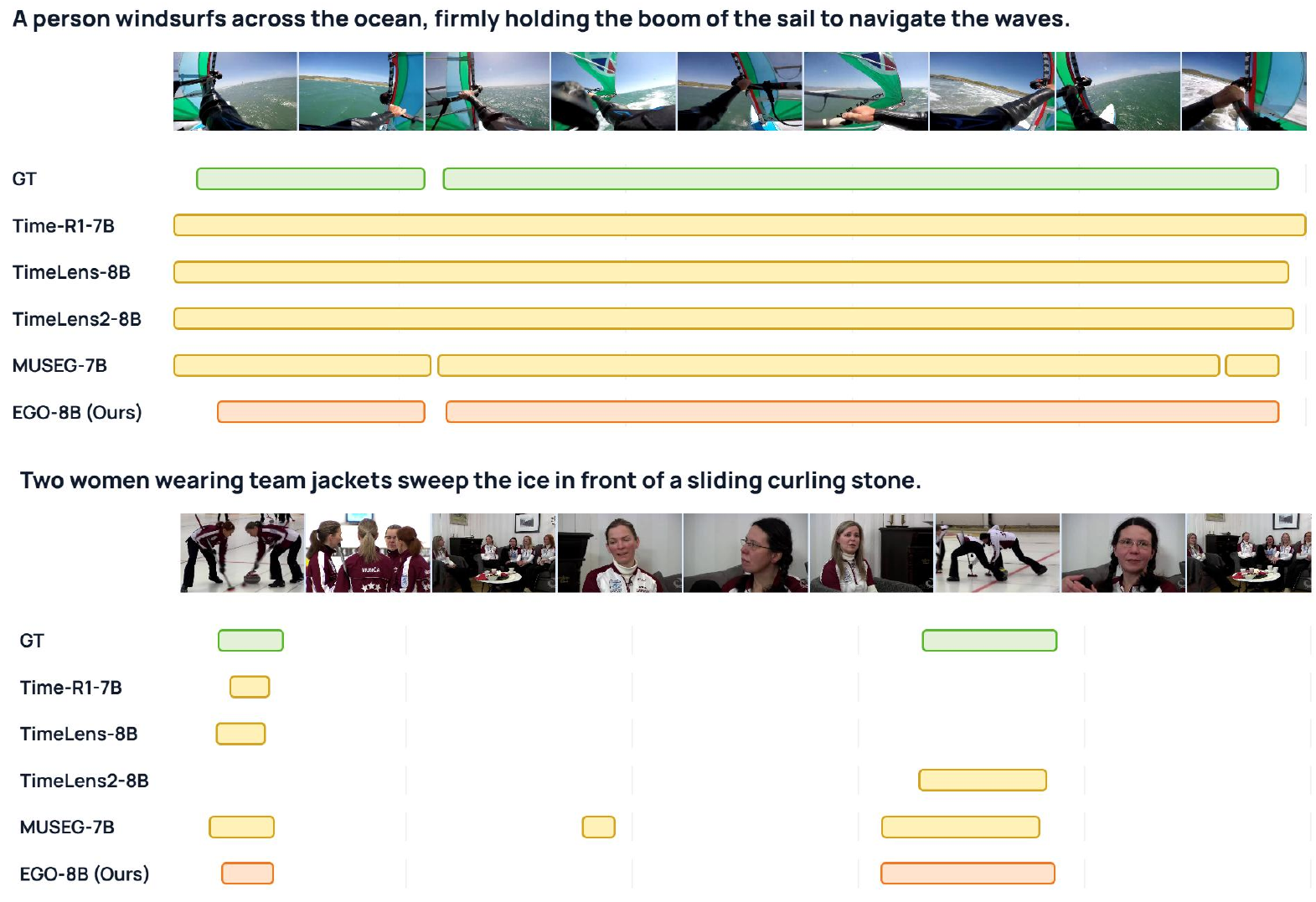}
        \caption{AnyMoment-HACS.}
        \label{fig:sub121}
    \end{subfigure}
    \hfill
    \begin{subfigure}{\textwidth}
        \centering
        \includegraphics[width=\textwidth]{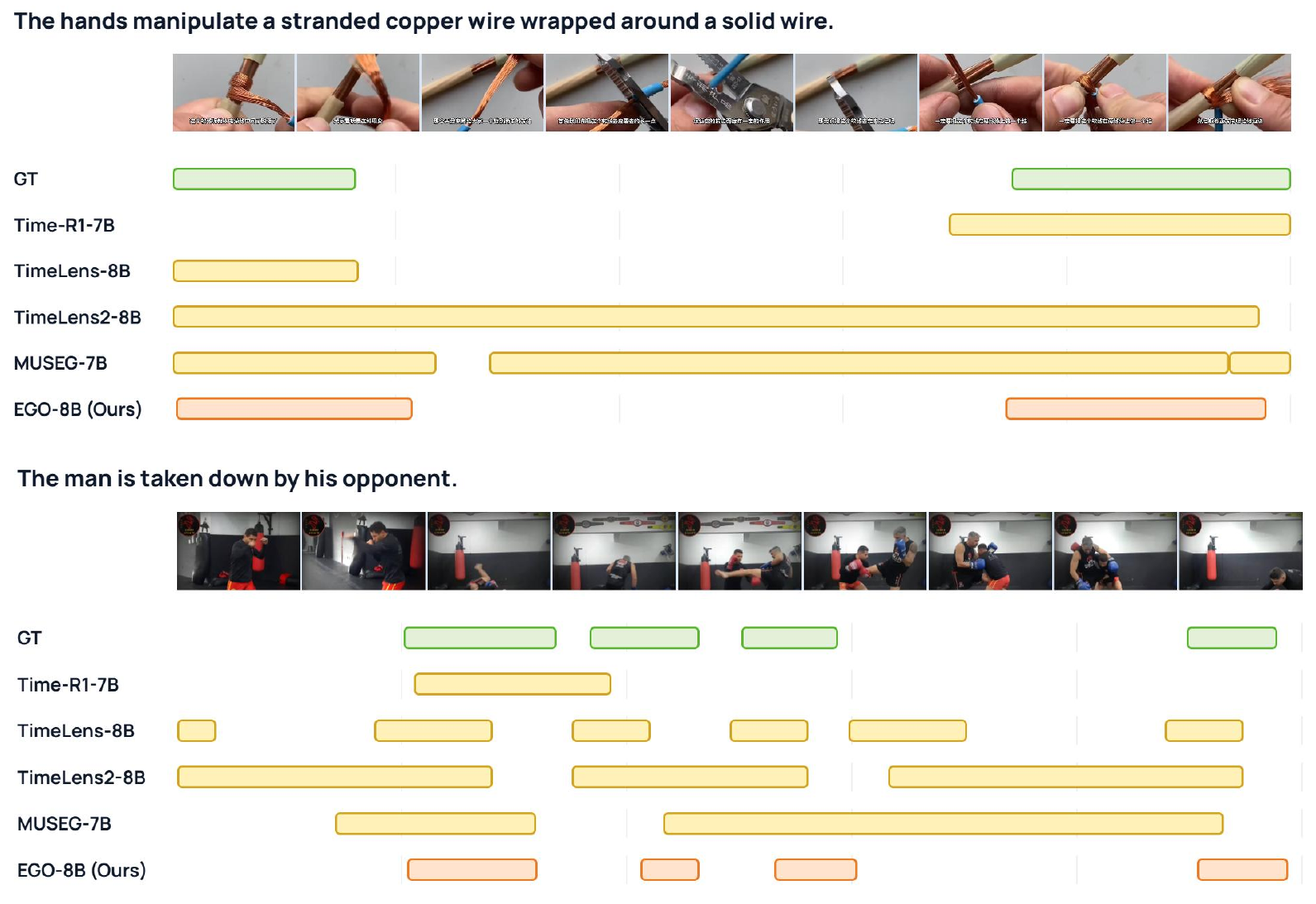}
        \caption{AnyMoment-InternVid.}
        \label{fig:sub221}
    \end{subfigure}

    \caption{Qualitative Comparisons on multi-segment data.}
    \label{fig:main2}
\end{figure}

\begin{figure}
    \centering
    \includegraphics[width=\linewidth]{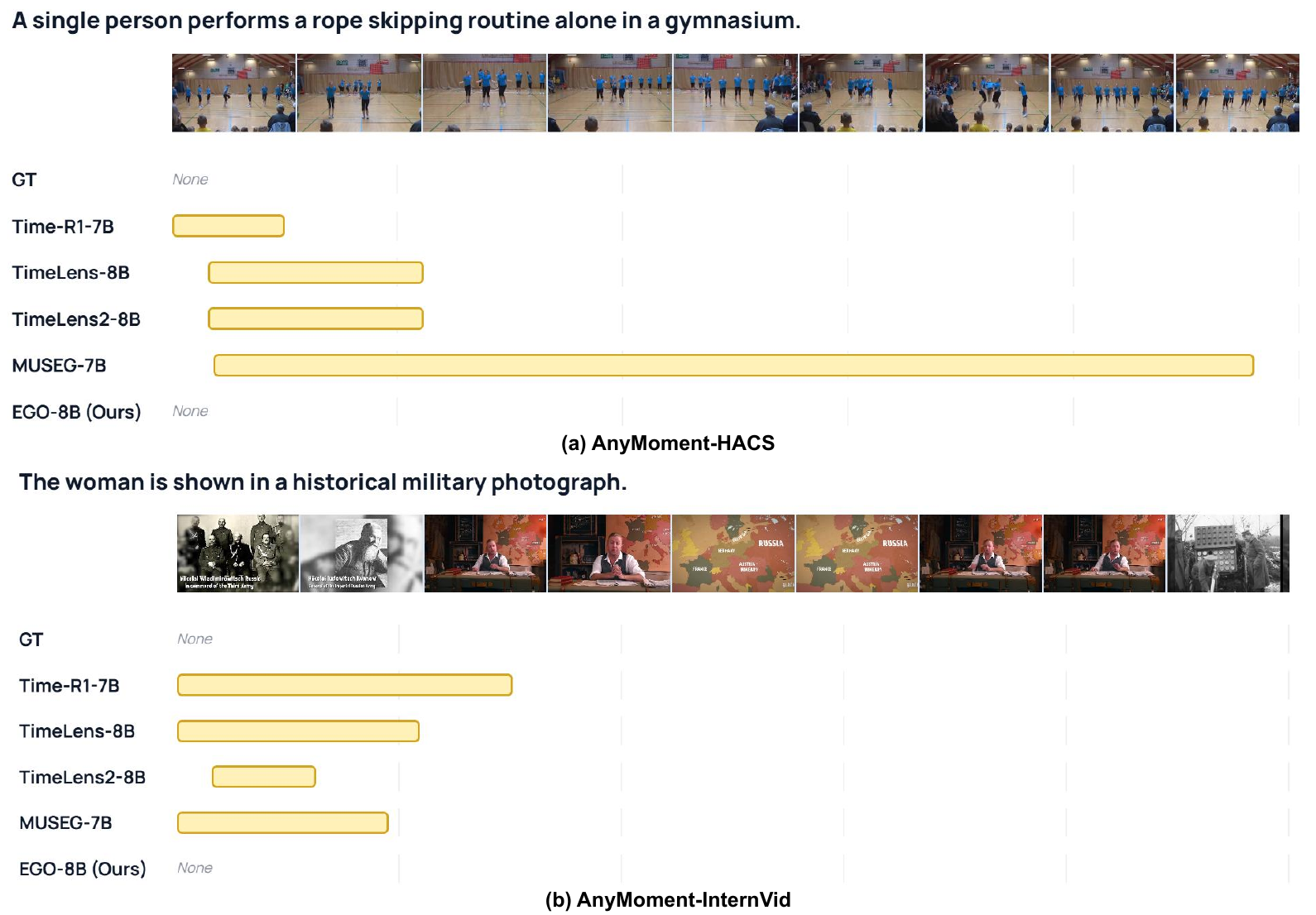}
    \caption{Qualitative Comparisons on zero-segment data.}
    \label{fig:vis_zero}
\end{figure}

Figures~\ref{fig:main2} and~\ref{fig:vis_zero} visualize model predictions on multi-segment and zero-segment queries, respectively.
As we can see, for multi-segment grounding, existing methods often miss valid occurrences, merge multiple events into overly long intervals, or produce extra predictions.
In contrast, EGO more consistently recovers all relevant moments with tighter temporal boundaries.
For zero-segment queries, existing methods frequently hallucinate temporal segments even when the target event is absent.
EGO correctly returns \texttt{None} in both examples, demonstrating the effectiveness of our zero-event data and rejection reward.
Together, these visualizations show that EGO improves both complete multi-event localization and reliable rejection of absent events.

\section{Dataset and Annotation Statistics}
\label{app:data}
\label{sec:annotation_statistics}

\subsection{Train/test statistics}
\label{app:split_statistics}

\begin{table}[H]
\centering
\caption{AnyMoment annotation statistics by source and split. A multi-target query has at least two ground-truth segments. ``Moments'' counts all positive temporal segments.}
\label{tab:split_statistics}
\setlength{\tabcolsep}{3.5pt}
\resizebox{\textwidth}{!}{%
\begin{tabular}{llrrrrrrrrrr}
\toprule
Source & Split & Videos & Hours & Queries & Zero & Single & Multi & Moments & \makecell{Words /\\Query} & \makecell{Seconds /\\Moment} \\
\midrule
HACS & Train & 13,798 & 610.4 & 28,060 & 13,280 & 0 & 14,780 & 57,626 & 15.1 & 22.1 \\
HACS & Test  & 3,198  & 133.1 & 3,200  & 405 & 265 & 2,530 & 11,101 & 17.3 & 20.1 \\
\midrule
InternVid & Train & 9,881 & 165.7 & 23,880 & 11,190 & 6,477 & 6,213 & 21,053 & 11.3 & 8.7 \\
InternVid & Test  & 2,373 & 35.2  & 3,000  & 1,112 & 788 & 1,100 & 3,448 & 10.3 & 9.0 \\
\midrule
\textbf{Total} & \textbf{Train} & \textbf{23,679} & \textbf{776.2} & \textbf{51,940} & \textbf{24,470} & \textbf{6,477} & \textbf{20,993} & \textbf{78,679} & \textbf{13.3} & \textbf{18.5} \\
\textbf{Total} & \textbf{Test}  & \textbf{5,571}  & \textbf{168.2} & \textbf{6,200}  & \textbf{1,517} & \textbf{1,053} & \textbf{3,630} & \textbf{14,549} & \textbf{13.9} & \textbf{17.5} \\
\bottomrule
\end{tabular}}
\end{table}

As shown in Table~\ref{tab:split_statistics}, the training set contains 51,940 queries, while the manually inspected test set
contains 6,200 queries. HACS training positives intentionally focus on repeated actions, whereas its test split adds 265 single-target cases. InternVid supplies 6,477 single-target training queries and thereby broadens both the visual domain and the event-count distribution. Train and test video identifiers are disjoint for both sources.
\subsection{Target-count and duration analysis}
\label{app:target_statistics}

\begin{figure}[H]
    \centering
    \includegraphics[width=\textwidth]{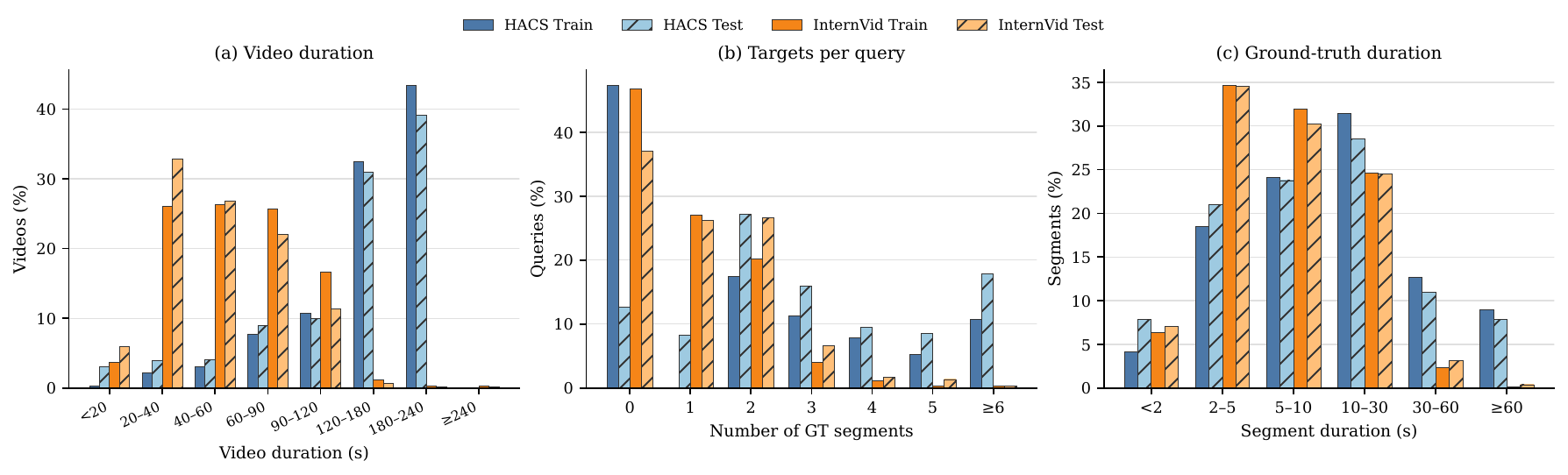}
    \caption{Distributions recomputed from the current annotations. Each series is normalized within its source and split. (a) Video duration uses unique video identifiers. (b) Query-level target counts group six or more segments in the final bin. (c) Ground-truth segment durations group segments of at least 60 seconds in the final bin.}
    \label{fig:dataset_statistics_latest}
\end{figure}

Figure~\ref{fig:dataset_statistics_latest} summarizes the temporal statistics of AnyMoment.
As shown in Fig.~\ref{fig:dataset_statistics_latest}(a), HACS and InternVid cover complementary video durations: HACS mainly contains longer videos, while InternVid is dominated by shorter clips, with similar train/test distributions within each source.
Figure~\ref{fig:dataset_statistics_latest}(b) shows that HACS places greater emphasis on repeated events and contains more queries with many target segments, whereas InternVid is more concentrated on queries with zero to two targets.
This complementary target-count distribution enables AnyMoment to cover both sparse and densely repeated events.
As shown in Fig.~\ref{fig:dataset_statistics_latest}(c), HACS also contains generally longer ground-truth segments, while InternVid is dominated by shorter events.
The train/test distributions remain consistent across both sources.
Overall, combining the two sources provides broad coverage in video length, target count, and event duration.

\subsection{Dataset quality}
\label{app:dataset_quality}

\paragraph{\zmh{Human verification.}}
\zmh{All 6,200 test samples are human-verified. Annotators receive machine labels as a reference and inspect the video and annotations. They remove event annotations inconsistent with the query, adjust inaccurate temporal boundaries with an instructed accuracy of $<1$ s, and add missing matching occurrences with their timestamps. A second annotator double-checks the resulting annotations; detected errors lead to reannotation, with the corrected results retained as the final labels. Human--MLLM disagreements are resolved in favor of human judgments, while human--human disagreements are resolved through this double-checking and reannotation procedure.}

\paragraph{Human agreement.}
Two annotators independently label the same samples.
\zmh{This independent double-annotation experiment is conducted on 200 randomly sampled test samples to evaluate inter-annotator agreement; all test samples undergo the human verification and subsequent double-checking procedure described above.}
For zero-target samples, agreement is the percentage for which both annotators judge the event absent.
For positive samples, we report the mean temporal IoU between their temporal annotations, following~\citep{sigurdsson2017actions}.

\begin{table}[ht]
\centering
\caption{Inter-annotator agreement by target type.}
\label{tab:human_agreement}
\setlength{\tabcolsep}{3pt}
\begin{tabular}{lc}
\toprule
Target type & Agreement (\%) \\
\midrule
Zero   & 95.0 \\
Single & 80.1 \\
Multi  & 77.4 \\
\bottomrule
\end{tabular}
\end{table}

As shown in Table~\ref{tab:human_agreement}, zero-target decisions are highly consistent.
Temporal boundaries are inherently more ambiguous, especially when an event repeats, yet agreement remains high: 80.1\% for single-target and 77.4\% for multi-target samples.
For context, \citet{sigurdsson2017actions} report 72.5\% temporal-IoU agreement on Charades, so the positive-sample agreement in AnyMoment is higher under the same type of overlap measure.

\paragraph{Stratified automatic-annotation accuracy.}
We compare the original automatic labels against the final human-adjusted labels on the test set.
Positive samples are counted as correct when tIoU$\geq0.7$, while zero-target samples require a correct absence decision.
Table~\ref{tab:auto_annotation_accuracy} reports accuracy by target type, data source, and mean target duration.

\begin{table}[ht]
\centering
\caption{Automatic-annotation accuracy (\%) under tIoU$\geq0.7$, stratified by target type, source, and mean segment duration.}
\label{tab:auto_annotation_accuracy}
\setlength{\tabcolsep}{3pt}
\begin{minipage}[t]{0.29\linewidth}
\vspace{0pt}
\centering
\textbf{By target type}\\[3pt]
\begin{tabular}{lc}
\toprule
Type & Accuracy \\
\midrule
Zero   & 96.5 \\
Single & 82.6 \\
Multi  & 80.6 \\
\bottomrule
\end{tabular}
\end{minipage}
\hfill
\begin{minipage}[t]{0.29\linewidth}
\vspace{0pt}
\centering
\textbf{By source}\\[3pt]
\begin{tabular}{lc}
\toprule
Source & Accuracy \\
\midrule
HACS      & 94.0 \\
InternVid & 86.9 \\
\bottomrule
\end{tabular}
\end{minipage}
\hfill
\begin{minipage}[t]{0.38\linewidth}
\vspace{0pt}
\centering
\textbf{By mean segment duration}\\[3pt]
\begin{tabular}{lc}
\toprule
Duration & Accuracy \\
\midrule
$<2$ s       & 79.0 \\
$2$--$<5$ s  & 83.5 \\
$5$--$<10$ s & 89.6 \\
$\geq10$ s   & 94.9 \\
\bottomrule
\end{tabular}
\end{minipage}
\end{table}

The 96.5\% zero-target accuracy supports the minimal-edit rejection pipeline.
Multi-target accuracy is only 2.0 points below single-target accuracy, indicating that the automatic pipeline usually recovers repeated moments rather than only one salient occurrence.
HACS is more accurate because it begins with expert temporal annotations, whereas InternVid trades some precision for open-domain coverage and scalability.
Accuracy increases with duration because an identical boundary displacement causes a larger relative tIoU decrease for a short segment.

\paragraph{Boundary errors.}
We additionally measure absolute boundary differences between the original automatic annotations and the final adjusted labels in Table~\ref{tab:boundary_errors}.

\begin{table}[ht]
\centering
\caption{Distribution (\%) of absolute start- and end-boundary errors.}
\label{tab:boundary_errors}
\setlength{\tabcolsep}{5pt}
\begin{tabular}{lcc}
\toprule
Absolute error & Start & End \\
\midrule
$\leq0.5$ s    & 64.8 & 64.8 \\
$>0.5$--$1$ s & 19.3 & 19.3 \\
$>1$--$2$ s   & 9.6  & 9.6  \\
$>2$--$5$ s   & 5.0  & 5.0  \\
$>5$ s         & 1.3  & 1.3  \\
\bottomrule
\end{tabular}
\end{table}

Overall, 84.1\% of both start and end boundaries are within one second of the final annotation, while only 1.3\% differ by more than five seconds.
Together with the human-agreement results, this suggests that most residual disagreement is localized near inherently ambiguous event boundaries rather than caused by missing or spurious events.

\subsection{\zmh{Domain, Action, and Scene Coverage}}
\label{app:semantic_coverage}

\begin{figure}[H]
\centering
\zmh{\includegraphics[width=\linewidth]{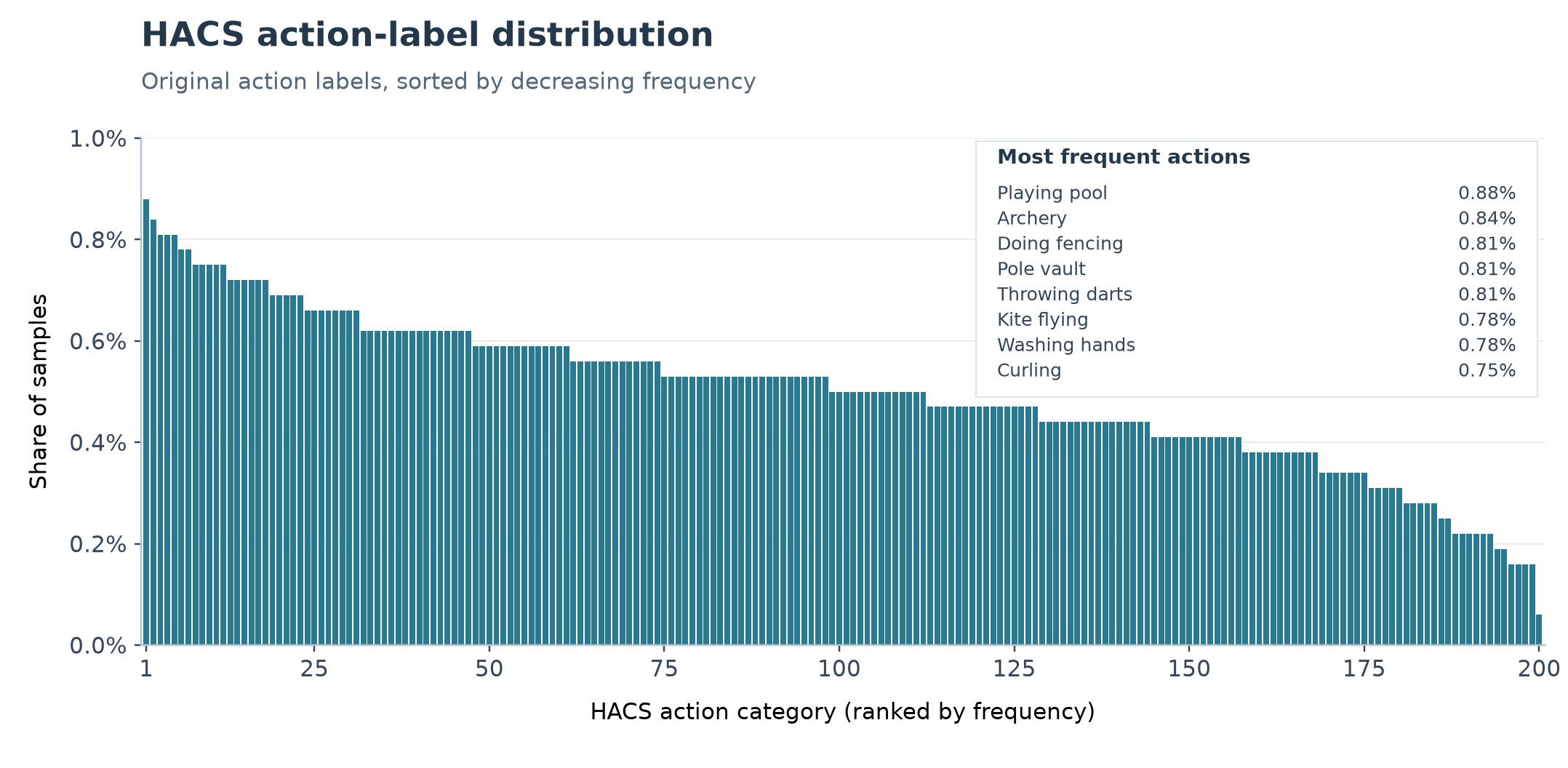}}
\caption{\zmh{Distribution of the original 200 HACS action labels, ranked by decreasing frequency. Frequencies are reported as percentages.}}
\label{fig:hacs_action_distribution}
\end{figure}

\zmh{To assess AnyMoment's semantic coverage and potential bias toward repetitive actions, Tables~\ref{tab:domain_distribution} and~\ref{tab:scene_distribution} report domain and scene distributions for each source. We additionally map HACS samples to its original 200 action labels and show their frequency distribution in Figure~\ref{fig:hacs_action_distribution}.}

\begin{table}[H]
\centering
\caption{\zmh{Domain distribution for the HACS and InternVid subsets.}}
\label{tab:domain_distribution}
\setlength{\tabcolsep}{3pt}
\begin{tabular}{lcc}
\toprule
\zmh{Category} & \zmh{HACS} & \zmh{InternVid} \\
\midrule
\zmh{Human activities} & \zmh{99.16} & \zmh{72.40} \\
\zmh{Animal activities} & \zmh{0.12} & \zmh{8.10} \\
\zmh{Transportation and machinery} & \zmh{0.50} & \zmh{7.60} \\
\zmh{Objects and static displays} & \zmh{0.22} & \zmh{10.47} \\
\zmh{Other} & \zmh{0.00} & \zmh{1.43} \\
\bottomrule
\end{tabular}
\end{table}

\begin{table}[H]
\centering
\caption{\zmh{Scene distribution for the HACS and InternVid subsets.}}
\label{tab:scene_distribution}
\setlength{\tabcolsep}{3pt}
\begin{tabular}{lcc}
\toprule
\zmh{Category} & \zmh{HACS} & \zmh{InternVid} \\
\midrule
\zmh{Indoor} & \zmh{20.67} & \zmh{33.80} \\
\zmh{Urban areas and streets} & \zmh{3.80} & \zmh{10.10} \\
\zmh{Rural areas and farmland} & \zmh{0.44} & \zmh{4.63} \\
\zmh{Natural environments} & \zmh{10.89} & \zmh{15.23} \\
\zmh{Sports} & \zmh{42.74} & \zmh{15.44} \\
\zmh{Water environments} & \zmh{13.26} & \zmh{13.83} \\
\zmh{Other} & \zmh{8.20} & \zmh{6.97} \\
\bottomrule
\end{tabular}
\end{table}

\zmh{AnyMoment broadly covers the original HACS action labels and includes diverse scenes, while InternVid adds animal activities, transportation, and object-centered content. Human activities still dominate both sources because they more readily provide repeated occurrences, including sports and everyday routines.}

\section{Method Details}
\label{app:method_details}

\subsection{Data Partition and Subset Composition}
\label{app:data_partition}

\begin{figure}[H]
    \centering
    \includegraphics[width=0.82\textwidth]{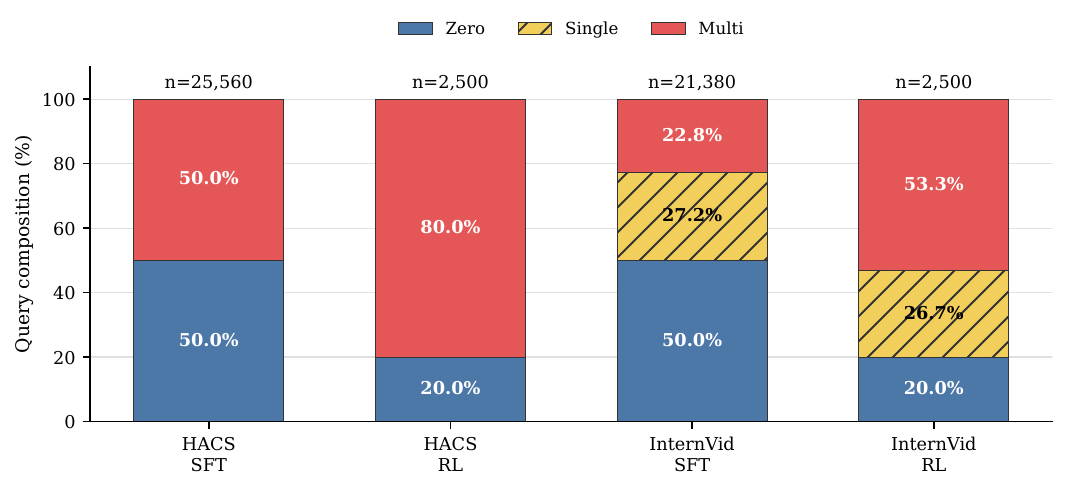}
    \caption{Query composition of the CoT SFT and RL data. Positive queries are summarized as single-target or multi-target. Totals above the bars give the number of queries.}
    \label{fig:sft_rl_composition}
\end{figure}

\zmh{Figure~\ref{fig:sft_rl_composition} summarizes the AnyMoment portions of the SFT and RL data. The SFT set contains 46,940 AnyMoment samples. RL uses 2,500 HACS and 2,500 InternVid samples, with zero-target examples occupying 20\% of each AnyMoment source. The remaining examples are selected with the bivariate difficulty-aware sampler. We additionally include 2,500 Time-R1 samples in RL, giving 7,500 RL samples in total. No Time-R1 data are used for SFT.}

\subsection{Data Difficulty Distribution}
\label{app:difficulty_distribution}

\begin{figure}[H]
    \centering
    \includegraphics[width=\textwidth]{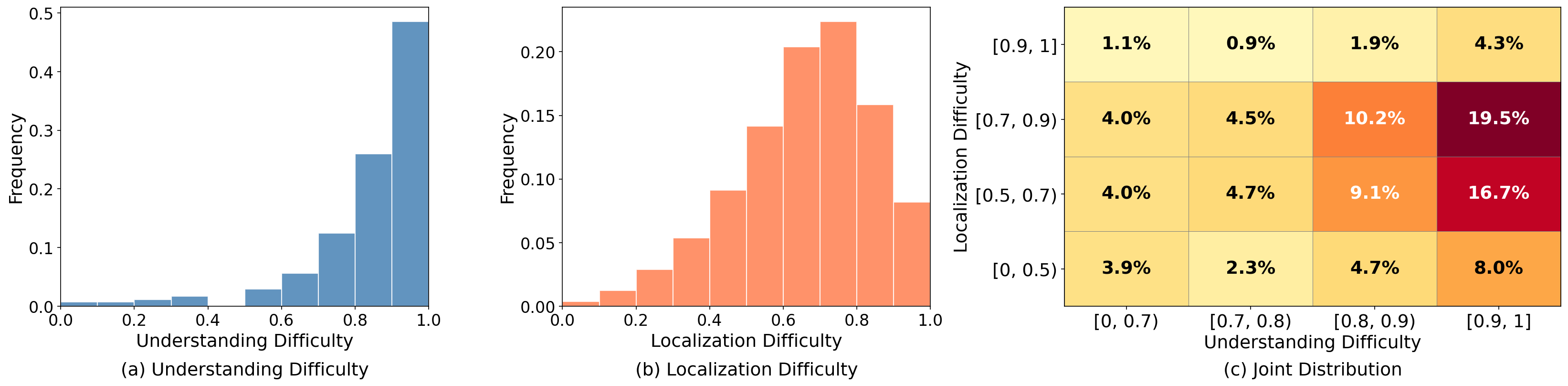}
    \caption{Distribution of understanding difficulty $d_u$, localization difficulty $d_l$, and their joint distribution for the RL candidate data. Larger values indicate harder examples.}
    \label{fig:difficulty_distribution}
\end{figure}

Figure~\ref{fig:difficulty_distribution} empirically supports treating the two difficulty dimensions separately. Understanding difficulty is strongly skewed toward hard examples: 74.4\% have $d_u\geq0.8$, so the base model frequently predicts an incorrect occurrence count. Localization difficulty is more dispersed, with 72.7\% of examples in the intermediate range $0.5\leq d_l<0.9$ and only 8.2\% in the highest bin. The joint heatmap further shows that high count difficulty does not imply uniformly maximal localization difficulty: 36.2\% of all examples have $d_u\geq0.9$ but $0.5\leq d_l<0.9$, whereas only 4.3\% fall in the joint top-right bin. A single scalar score would obscure this structure. The bivariate sampler can instead emphasize the populous challenging-but-learnable regions while excluding examples for which both dimensions are exactly one.

\subsection{Video Input}
\label{app:video_input}

\zmh{For all the experiments, videos are sampled at 2 FPS, with at most 768 frames and dynamically adjusted resolution targeting approximately 3,584 visual tokens. The decoding parameters use temperature 0, top-p 1.0, repetition penalty 1.05, and a maximum of 1,024 output tokens. Grounding baselines retain their native training-time output formats. Format-specific regular expressions parse the temporal intervals, and no evaluated sample is assigned zero due to a parsing failure. The model-specific prompt formats are given in Appendix~\ref{app:baselines}.}

\subsection{Supervised Fine-Tuning}
\label{app:sft}

For the AnyMoment experiments, we initialize EGO-7B from Qwen2.5-VL-7B-Instruct and EGO-8B from Qwen3-VL-8B-Instruct, matching the two backbone groups in Table~\ref{tab:anymoment_main}. SFT is performed with LoRA. We use LoRA rank 8, alpha 8, dropout 0.05, one training epoch, global batch size 32, learning rate $2\times10^{-4}$, warmup ratio 0.03, a cosine learning-rate schedule, bf16 training, gradient checkpointing, and DeepSpeed ZeRO-2.
The vision tower, LLM base weights, and merger are frozen during SFT. LoRA is applied only to the language model modules.

\subsection{Reinforcement Learning}
\label{app:rl}

RL starts from the SFT checkpoint and uses GRPO in VERL. We train for 2 epochs on 8 NPUs with train batch size 16, rollout number $N=8$, actor learning rate $1\times10^{-6}$, and KL loss coefficient $\beta=0.01$.
The vision tower remains frozen during RL. \zmh{For AnyMoment, the RL mixture contains 2,500 HACS, 2,500 InternVid, and 2,500 Time-R1~\citep{wang2025timer1} samples. The retrained MUSEG and Time-R1 baselines use the same training data and budgets as EGO.}

\subsection{\zmh{OMTG Training Configuration}}
\label{app:omtg_training}

\zmh{EGO-4B uses OMTG-46K for SFT and RL, following OMTG's data protocol with 46K SFT samples and a 10K-sample RL subset. SFT starts from Qwen3-VL-4B-Instruct; the resulting SFT checkpoint initializes RL. Since the dataset does not provide our occurrence-specific CoT annotations, SFT uses direct grounding answers without CoT supervision. The learning rate, training epochs, and other optimization settings follow OMTG.}

\subsection{Global Reward Definitions}
\label{app:global_rewards}

For a rollout with ground-truth set $\mathcal{G}=\{g_i\}_{i=1}^{K}$ and parsed prediction set $\mathcal{P}=\{p_j\}_{j=1}^{M}$, the response-level reward in Eq.~\ref{eq:global_reward} is the unweighted sum
\begin{equation}
\mathcal{R}^{\mathrm{global}}=
\mathcal{R}_{\mathrm{format}}+
\mathcal{R}_{\mathrm{match}}+
\mathcal{R}_{\mathrm{count}}+
\mathcal{R}_{\mathrm{cons}}+
\mathcal{R}_{\mathrm{rej}}.
\end{equation}
The format reward is one only when the response follows the required \texttt{<think>...</think><answer>...</answer>} structure. The count and rejection terms are
\begin{equation}
\mathcal{R}_{\mathrm{count}}=\mathbb{I}[K=M],\qquad
\mathcal{R}_{\mathrm{rej}}=
\begin{cases}
1, & (K=0\land M=0)\lor(K>0\land M>0),\\
0, & \text{otherwise.}
\end{cases}
\end{equation}
The signed rejection term explicitly penalizes a nonempty prediction for a zero-target query and an empty prediction for a positive query; the matching and count terms then refine the quality of positive predictions.
For temporal matching, we solve maximum-weight one-to-one Hungarian matching $\sigma^*$ and normalize by the larger set size:
\begin{equation}
\mathcal{R}_{\mathrm{match}}=
\begin{cases}
\dfrac{\sum_{(i,j)\in\sigma^*}\operatorname{IoU}(g_i,p_j)}{\max(K,M)}, & K>0,\ M>0,\\[5pt]
0, & \text{otherwise}.
\end{cases}
\end{equation}
Finally, $\mathcal{R}_{\mathrm{cons}}=1$ only when the number of reasoning-stage timestamp pairs, and the number of final-answer intervals agree, and corresponding reasoning/final timestamps match within $10^{-3}$ seconds.

\section{Evaluation Metrics}
\label{app:evaluation_metrics}

For AnyMoment, rejection treats an empty ground-truth set as the positive class. A true positive is a zero-target query predicted as empty, a false positive is a positive-target query predicted as empty, and a false negative is a zero-target query with a nonempty prediction. We report
\begin{equation}
\mathrm{RejP}=\frac{\mathrm{TP}_{\mathrm{rej}}}{\mathrm{TP}_{\mathrm{rej}}+\mathrm{FP}_{\mathrm{rej}}},\quad
\mathrm{RejR}=\frac{\mathrm{TP}_{\mathrm{rej}}}{\mathrm{TP}_{\mathrm{rej}}+\mathrm{FN}_{\mathrm{rej}}},\quad
\mathrm{RejF1}=\frac{2\,\mathrm{RejP}\,\mathrm{RejR}}{\mathrm{RejP}+\mathrm{RejR}}.
\end{equation}
If $K>0$, the sample contributes to localization metrics. F1@$\tau$ uses one-to-one greedy matching over all prediction-GT pairs whose IoU is at least threshold $\tau$. Precision, recall, and F1 are
\begin{equation}
\mathrm{Precision}_{\tau}=\frac{\mathrm{TP}_{\tau}}{M},\quad
\mathrm{Recall}_{\tau}=\frac{\mathrm{TP}_{\tau}}{K},\quad
\mathrm{F1}_{\tau}=\frac{2\mathrm{Precision}_{\tau}\mathrm{Recall}_{\tau}}{\mathrm{Precision}_{\tau}+\mathrm{Recall}_{\tau}}.
\end{equation}
We report F1@0.5 and F1@0.7 in the main paper.

mIoU is computed by Hungarian bipartite matching and normalized by $\max(K,M)$:
\begin{equation}
\mathrm{mIoU}=\frac{\sum_{(i,j)\in\sigma^*}\mathrm{IoU}_{ij}}{\max(K,M)}.
\end{equation}
All non-zero-sample metrics are averaged over non-zero samples only.

\section{Prompts}
\label{app:prompts}

\subsection{Prompts for Data Collection}
\label{app:data_collection_prompts}

We use Gemini-3-Pro~\citep{comanici2025gemini25pushingfrontier} for the data annotation and collection. The detailed prompts are as follows.

\subsubsection{HACS-Based Annotation}
The HACS branch starts from human-verified temporal action annotations. Since HACS labels are closed-set action categories, we convert each action label and its repeated temporal instances into a free-form natural-language query. The annotation prompt asks the MLLM to summarize only the behavior shared by all provided target segments.

\begingroup\small
\begin{Verbatim}[breaklines=true,breaksymbolleft={},breaksymbolright={},breakindent=0pt]
You are a video content understanding and fine-grained description expert who
strictly follows instructions. Your task is to generate a set of high-precision
text descriptions for several target segments of <action_type> based on the
given video, for use in video segment retrieval and discrimination.

Generate a global description `global_query` that meets the following
requirements:
1. It must match all given segments and summarize only the shared observable
   behavior pattern across these segments.
2. It should be only 1 sentence.
3. Prefer the structure: subject(like person/people/animal/object) + action +
   key visible details.
 \end{Verbatim}
\endgroup

\subsubsection{InternVid-Based Annotation}
The InternVid branch is designed to scale beyond human-action categories. We first identify subjects or objects that perform repeated activities, and then ask the MLLM to produce dense timestamped captions for each repeated event.

\begingroup\small
\begin{Verbatim}[breaklines=true,breaksymbolleft={},breaksymbolright={},breakindent=0pt]
You are a senior data annotation expert proficient in generating high-quality
annotation data for the Video Temporal Grounding task.
Given a video {video_name}.mp4, you must output {video_name}.json. You need to
identify potential repeated events in the video. The final JSON file should
contain several `masklet_id` and their corresponding `dense_captions`:
1. `masklet_id`: Subjects appearing in the video, such as people, animals, or
   objects, which must perform repeated actions in the video.
2. `dense_captions`: All segments where this `masklet_id` performs an activity
   in the video. For each segment, provide all the start time (`start_time`),
   end time (`end_time`), a description of the event/activity (`caption`).
   - Caption format: "The <subject_category_name> <verb phrase>
     <goal/context>."
\end{Verbatim}
\endgroup

\subsubsection{Rejection Query Construction}
For every positive query, we create semantically close hard negatives by minimally editing the query so that it no longer matches any target segment. The prompt also asks for an observable reason, which is later used as supervision for zero-segment CoT examples.

\begingroup\small
\begin{Verbatim}[breaklines=true,breaksymbolleft={},breaksymbolright={},breakindent=0pt]
You are an expert in video content understanding and fine-grained video
annotation. Your task is to generate precise text descriptions for multiple
target video segments based on the input video.
You will be given the following inputs:
- `video`: the full original video
- `segments`: a list of target segment time intervals, <target_gt>; the `i`-th
  segment corresponds to `[si, ei]`
- `global_query`: the shared description, <shared_global_query>, which applies
  to all target segments
Generate one `global_rejection_query` and one corresponding
`global_rejection_reason`.

Objective: Create a description that is semantically close to `global_query` but
does not match any of the target segments.

Annotation Guidelines:
- The `global_rejection_query` must be derived from `global_query`.
- Introduce one or a small number of key deviations from `global_query`.
- The deviation must be natural, plausible, and visually meaningful.
- Do not use absurd, contradictory, or intentionally unreasonable changes.
- The resulting description must not match any of the given target segments.

Acceptable Deviation Types include changing the action direction or action
result, changing the key object, changing the scene condition, or changing the
interaction relationship.

Reason Requirement: Generate `global_rejection_reason` to explain why
`global_rejection_query` does not match any segment in the video. The reason
must be concise, specific, and based on observable mismatch.
\end{Verbatim}
\endgroup

\subsubsection{Quality Control}
We apply two automatic quality-control checks before training. First, each annotated segment is cropped and sent to an MLLM to verify whether the clip matches the query. Second, the complement of the annotated segment is checked for leakage, i.e., whether the same event appears outside the labeled windows.

\paragraph{Segment-query consistency prompt.}
\begingroup\small
\begin{Verbatim}[breaklines=true,breaksymbolleft={},breaksymbolright={},breakindent=0pt]
Given the video clip extracted from a long video and a query, determine how well
the video clip matches the query with a score.

Focusing solely on whether the described objects, motions, and relative order of
sub-events (if any) appear in this video clip. Do NOT consider where or how many
times these query sub-events occur in the original long video.

Scoring Criteria:
1. Exact Match (score = 1.0): The video clip fully depicts all the content
   described in the query.
2. Partial Match (0 < score < 1.0): The clip contains only some of the
   sub-events or details mentioned in the query.
3. No Match or Inconsistency (score = 0.0): The clip does not contain any of the
   described content, or the visual content contradicts the query.

Query: "{sentence_query}"

Provide a single score between 0 and 1 representing the degree of alignment.
And output a sentence describing the clip and the length of clip. The format is:
Score: <a number between 0 and 1>
Description: <a sentence>
\end{Verbatim}
\endgroup

\paragraph{Leakage-detection prompt.}
\begingroup\small
\begin{Verbatim}[breaklines=true,breaksymbolleft={},breaksymbolright={},breakindent=0pt]
Given a video clip and a query, compute the total amount of time (in seconds)
during which the described event occurs in this video clip.

The video clip is constructed by removing an interval from the original video:
- Original video duration: {duration} seconds
- Removed segment: [{start}, {end}] seconds
- Evaluated clip: segments [0, {start}) and ({end}, {duration}] concatenated
  together
- Current video duration: {new_duration} seconds

Task:
- Examine the concatenated video clip and identify all temporal intervals where
  the query event occurs.
- Sum up the durations (in seconds) of these detected intervals to get a total
  occurrence time.

Formatting requirements:
- If the query event does not occur at all in the video clip, return `0.0`.
- If the event occurs multiple times, sum up each occurrence's duration and
  return the total as a floating-point number.

Query: "{sentence_query}"

Provide the result as a single number indicating the total seconds of
query-event occurrence.
\end{Verbatim}
\endgroup

\subsection{Prompts for CoT Data Construction}
\label{app:cotrl}

\paragraph{CoT sub-query construction.}
For positive examples, we generate a segment-specific query for each ground-truth segment. The generated sub-query preserves the global query as much as possible and adds only directly observable details needed to distinguish one occurrence from the others. If visual differences are insufficient, ordinal expressions such as ``for the first time'' are used.

\begingroup\small
\begin{Verbatim}[breaklines=true,breaksymbolleft={},breaksymbolright={},breakindent=0pt]
For each target segment, inspect the visual content and rewrite `global_query`
into a segment-specific description, `segment_queries[i]`.

Objective: Generate one description for each segment that uniquely identifies
that segment among the target segments.

Annotation Guidelines:
- Each `segment_queries[i]` must be derived from `global_query`.
- Preserve the original wording and sentence structure of `global_query` as much
  as possible.
- Add only the minimum directly observable visual information needed to
  distinguish the segment from the other target segments.
- Include only information that is directly visible in the segment.
- Do not add inferred, subjective, causal, or non-visible information.
- Do not rewrite more than necessary.

Fallback Rule:
If some target segments cannot be reliably distinguished by direct observable
visual differences alone, use ordinal expressions such as "for the first time"
or "for the second time" according to chronological order.
\end{Verbatim}
\endgroup

The final supervised response uses the structured schema:
\begin{quote}\small
\texttt{<think>} I need to localize the moments relevant to \texttt{\{QUERY\}}. The corresponding segments are as follows. \texttt{\{SUB\_QUERY\_1\}} This occurs from \texttt{\{START\_1\}} to \texttt{\{END\_1\}} seconds. ... \texttt{</think><answer>[[START\_1s, END\_1s], ...]</answer>}
\end{quote}
For zero-segment examples, the rejection reason generated by the annotation pipeline is used as the reasoning content, and the final answer is \texttt{[]}.

\subsection{Training and Test Prompt for EGO}
\label{app:ego_prompt}

During both training and evaluation of EGO, we use the following prompt:
\begingroup\small
\begin{Verbatim}[breaklines=true,breaksymbolleft={},breaksymbolright={},breakindent=0pt]
To accurately pinpoint the event '{query}' in the video, determine the precise
time periods of the event.
The event may appear multiple times or zero times in the video.

Output your thought process within the <think> </think> tags, including analysis
of the video timeline with specific time ranges.

Then, provide the list of start and end times within the <answer> </answer> tags.
The time format MUST be precise to two decimal places and end with 's'
(e.g., xx.xxs). The output format should be '[[start1, end1], [start2, end2]]'.
For example: [[12.54s, 17.83s], [25.10s, 30.50s]] or [] if the event does not
appear.
\end{Verbatim}
\endgroup

\subsection{Test Prompts for Other Baselines}
\label{app:baselines}

For each baseline, we keep its original output style as much as possible and minimally modify the prompt to allow zero, single, or multiple segments.

\paragraph{MUSEG prompt.}
\begingroup\small
\begin{Verbatim}[breaklines=true,breaksymbolleft={},breaksymbolright={},breakindent=0pt]
You are given a video containing a series of actions. Watch the video carefully
and find all the visual events belonging to the action category: {query} The
event might appear multiple times or 0 times. First, output reasoning process in
<think> </think> tags. The reasoning process must REFER TO SPECIFIC TIMESTAMPS
TO TELL WHERE YOU GET THE INFORMATION FROM THE VIDEO. Then summarize your
reasoning process above and output selected segments like
"<answer>X.XX-X.XX</answer>". If there are multiple segments, separate them with
spaces like "<answer>X.XX-X.XX X.XX-X.XX</answer>". If the event does not
appear, output "<answer> </answer>". Your output format should be like
"<think>...</think><answer>...</answer>".
\end{Verbatim}
\endgroup

\paragraph{Time-R1 prompt.}
\begingroup\small
\begin{Verbatim}[breaklines=true,breaksymbolleft={},breaksymbolright={},breakindent=0pt]
To accurately pinpoint the event '{query}' in the video, determine the precise
time period of the event. The event might appear multiple times or 0 times.

Output your thought process within the <think> </think> tags, including analysis
with specific time ranges (xx.xx to xx.xx) in <timestep> </timestep> tags.

Then, provide the start and end times (in seconds, precise to two decimal
places) in the format 'start time to end time' within the <answer> </answer>
tags. If there are multiple segments, separate them with comma like
"<answer>X.XX to X.XX, X.XX to X.XX</answer>". If the event does not appear,
output "<answer> </answer>".
\end{Verbatim}
\endgroup

\paragraph{VideoChat-R1.5 prompts.}
\begingroup\small
\begin{Verbatim}[breaklines=true,breaksymbolleft={},breaksymbolright={},breakindent=0pt]
To accurately pinpoint the event "{query}" in the video, determine the precise time 
period of the event. The event might appear multiple times or 0 times.

Provide the start and end times (in seconds, precise to two decimal places) in the format 
of [(s1, e1), (s2, e2), ...] within the <answer> </answer> tags. For example: <answer>
[(12.54, 17.83)]</answer> or <answer>[]</answer> if the event does not appear.
\end{Verbatim}
\endgroup

\paragraph{TimeLens prompts.}
\begingroup\small
\begin{Verbatim}[breaklines=true,breaksymbolleft={},breaksymbolright={},breakindent=0pt]
Please find all visual events described by the sentence '{query}', determining their 
starting and ending times. The format should be: 'The events happen in 
[[<start time>, <end time>], ...] seconds'. 
If the event does not occur, return '[]'.",
\end{Verbatim}
\endgroup

\paragraph{TimeLens2 prompts.}
\begingroup\small
\begin{Verbatim}[breaklines=true,breaksymbolleft={},breaksymbolright={},breakindent=0pt]
You are given a video.
Task: temporal retrieval.
Given the query: "{query}", return ALL time spans (in seconds) where the query is relevant.
Output format MUST be a JSON array of [start, end] pairs, e.g. [[0, 3.5], [10, 12]].
\end{Verbatim}
\endgroup